\documentclass[11pt,letterpaper]{article}
\usepackage[margin=1in]{geometry}

\usepackage{amsmath,amsfonts,bm}

\def\eqref#1{equation~\ref{#1}}

\def\1{\bm{1}}

\DeclareMathAlphabet{\mathsfit}{\encodingdefault}{\sfdefault}{m}{sl}
\SetMathAlphabet{\mathsfit}{bold}{\encodingdefault}{\sfdefault}{bx}{n}

\newcommand{\E}{\mathbb{E}}

\newcommand{\KL}{D_{\mathrm{KL}}}

\renewcommand{\eqref}[1]{\textup{(\ref{#1})}}

\usepackage{iftex}
\ifPDFTeX
  \usepackage[utf8]{inputenc}
\fi
\usepackage[T1]{fontenc}
\usepackage{lmodern}
\usepackage[authoryear,round]{natbib}
\usepackage{url}
\usepackage{booktabs}
\usepackage{array}
\usepackage{amsfonts}
\usepackage{nicefrac}
\usepackage{microtype}
\usepackage{xcolor}
\usepackage{amsmath}
\usepackage{amsthm}
\usepackage{graphicx}
\usepackage{subcaption}
\usepackage{algorithm}
\usepackage[noend]{algpseudocode}
\usepackage{amssymb}

\theoremstyle{plain}
\newtheorem{theorem}{Theorem}

\newtheorem{proposition}{Proposition}

\theoremstyle{definition}

\theoremstyle{remark}

\DeclareMathOperator{\TV}{TV}

\newcommand{\method}{BReSC}
\newcommand{\m}{\texttt{[MASK]}}

\usepackage{placeins}
\usepackage[colorlinks=true,allcolors=blue]{hyperref}
\newcommand{\goodans}[1]{\textcolor{blue!60!black}{#1}}
\newcommand{\badans}[1]{\textcolor{red!60!black}{#1}}

\title{\bfseries MCMC-Guided Remasking for Discrete Diffusion:\\
Bias-Controlled Parallel Inference}
\author{%
Yuchen Lou$^{1,}$\thanks{Yuchen Lou and Xiaotian Wang contributed equally to this work.}\quad
Xiaotian Wang$^{2,}$\footnotemark[1]\quad
Minshuo Chen$^{2}$\quad
Chang-Han Rhee$^{2}$\\[5pt]
\normalsize $^{1}$Massachusetts Institute of Technology \quad $^{2}$Northwestern University\\[2pt]
\normalsize\texttt{yclou@mit.edu}\quad\texttt{xiaotianwang2025@u.northwestern.edu}\\
\normalsize\texttt{minshuo.chen@northwestern.edu}\quad\texttt{chang-han.rhee@northwestern.edu}
}
\date{}

\hypersetup{
  pdftitle={MCMC-Guided Remasking for Discrete Diffusion: Bias-Controlled Parallel Inference},
  pdfauthor={Yuchen Lou, Xiaotian Wang, Minshuo Chen, Chang-Han Rhee}
}

\begin{document}
\maketitle

\begin{abstract}
Masked diffusion models (MDMs) offer a promising alternative to autoregressive language models by enabling parallel token generation.
Recent self-correction techniques, such as remasking, can improve generation quality, but their behavior under parallel token updates still remains poorly understood.
In particular, {the induced transition kernels can deviate from the desired sampling dynamics}, undermining the motivation of diffusion-based generation.
In this work, we introduce \textbf{\method{}} ({\bf B}alanced {\bf Re}masking with {\bf S}taleness {\bf C}ontrol), a training-free remasking sampler grounded in a principled Markov chain Monte Carlo (MCMC) viewpoint.
We identify two fundamental biases in parallel remasking: drift bias caused by unbalanced transitions, and a staleness bias caused by simultaneously updating coupled tokens from stale contexts.
\method{} addresses these biases through an entropy-balanced remasking policy {satisfying coordinate-wise detailed balance}, together with an online optimization routine that reduces a staleness proxy by suppressing high-interference parallel updates.
We theoretically characterize both biases under idealized assumptions, guiding the design of our practical sampler.
We benchmark \method{} on OpenWebText unconditional generation and downstream LLaDA tasks against existing baselines.
\end{abstract}

\section{Introduction}
\label{sec:intro}

Diffusion models have gained significant traction for their ability to generate high-quality continuous data such as images and videos \citep{ho2020denoising,song2019generative}.
Recently, discrete counterparts of diffusion models \citep{austin2021structured,campbell2022continuous,chang2022maskgit,gong2022diffuseq,li2022diffusion,lou2023discrete,sahoo2024simple} have emerged as a compelling alternative to autoregressive (AR) transformers for language generation \citep{chang2022maskgit,gong2022diffuseq,li2022diffusion,sahoo2024simple}, promising to accelerate text generation via parallel decoding.
In particular, masked diffusion models (MDMs) \citep{chang2022maskgit,nie2025large,sahoo2024simple,shi2024simplified,ye2025dream} have become the standard in this space.
Unlike AR models that generate tokens strictly left-to-right, MDMs predict multiple tokens simultaneously, leveraging a special \texttt{[MASK]} token to iteratively construct sequences.

However, standard discrete diffusion lacks the ability to refine outputs, and its sampling often suffers from a ``locked-in'' problem: once a token is unmasked, the decision is not reversible, so early prediction biases can cascade into global incoherence.
To mitigate this issue, several methods~\citep{ben2025accelerated,campbell2022continuous,wang2025remasking} introduce  remasking mechanisms that allow the model to delete and regenerate tokens during inference,  providing an ``undo'' button for refinement.
This naturally raises a central question: how should one decide which tokens to remask?
Existing training-free samplers typically use model confidence or related reliability scores~\citep{ben2025accelerated,dong2025saber,ouyang2026training,wang2025remasking,zhai2026core} for such a decision.
While empirically effective, these methods can generally modify the sampling transition, and
in particular, the resulting kernels need not preserve a {meaningful target,} weakening the probabilistic foundation of diffusion sampling.
Another line of work learns remasking or correction policies through additional training~\citep{hersche2025softmasked,huang2025don,meshchaninov2025guided,kim2025fine,rout2025anchored,schiff2026learn,zhao2024informed}, but such methods introduce extra training cost, are often task-dependent, and still mostly lack an invariance guarantee.
Therefore, existing remasking policies are best viewed as effective heuristic refinement procedures rather than principled samplers.

\begin{figure}[t]
    \centering
    \includegraphics[width=\linewidth]{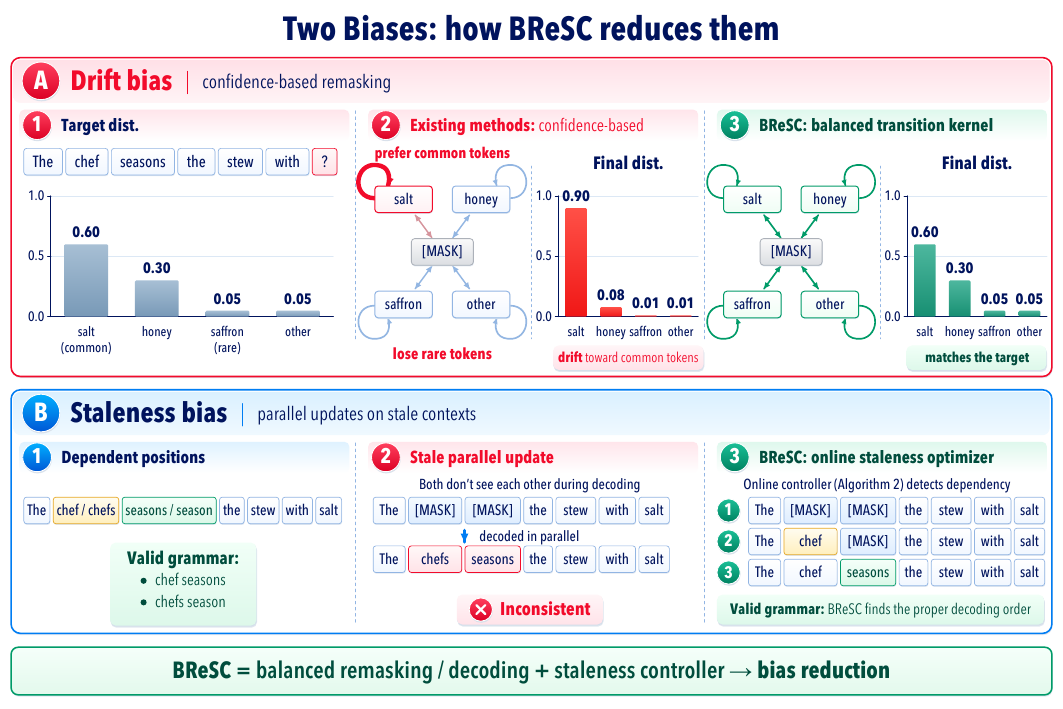}

    \caption{
    Two layers of remasking bias in the MCMC view.
    \emph{Drift bias} arises when the local remask/decode kernel does not preserve the chosen target distribution; we address it by balancing the one-site dynamics, making the sequential kernel target-invariant.
    \emph{Staleness bias} arises in practical parallel sampling, where several tokens are evaluated from one stale snapshot; we address it by optimizing joint updates to reduce estimated interference.
    }
    \label{fig:two-inconsistencies}
\end{figure}

This motivates the following foundational question:
\begin{quote}
{
\emph{Can we design a training-free, parallel remasking sampler which is anchored to a meaningful target distribution?}
}

\end{quote}

To answer this question, we focus on the {\it remasking correction loop at a fixed noise level} first proposed by \citet{wang2025remasking} (see Section~\ref{sec:background}), and formulate such remasking-based inference through the principled lens of \textbf{Markov Chain Monte Carlo (MCMC)}.
This perspective reveals two fundamental sources of bias that can move the practical parallel sampler away from target-preserving dynamics:
(i) a \textit{drift bias} from remasking--decoding transitions that violate detailed balance, a central route to stationarity in MCMC~\citep{levin2017markov,robert2004monte}, and
(ii) a \textit{staleness bias} from parallel updates of coupled tokens using stale contexts.
We address these two biases separately.
First, we introduce an entropy-balanced policy that uses token uncertainty to decide which tokens to remask/decode.
We couple these decisions so that the one-site updates satisfy detailed balance and the sequential sweep preserves the chosen target under the ideal-denoiser assumption at a fixed noise level and entropy cache.
Second, building on coupling techniques from asynchronous Gibbs sampling~\citep{desa2016rapid}, we derive a one-sweep discrepancy bound and use it to motivate an online controller that reduces an estimated staleness cost.
The controller is implemented through a primal--dual Lagrangian routine, practical at inference time; see Figure~\ref{fig:two-inconsistencies} for an illustration of the two biases and our solutions.

The resulting algorithm, \method{} ({\bf B}alanced {\bf Re}masking with {\bf S}taleness {\bf C}ontrol), is a fully training-free and plug-and-play parallel sampler for existing MDMs.
In the idealized sequential setting, \method{} is free from drift and staleness biases.
In practical parallel inference, it uses efficient estimation and adaptation to remain anchored to a target preferred at inference time.
Beyond its theoretical grounding, \method{} also improves text-generation efficiency by $\sim4\times$ in terms of sampling steps and $\sim2.38\times$ in terms of wall-clock time, and outperforms strong training-free baselines e.g. ReMDM~\citep{wang2025remasking} on large-scale downstream tasks.
Other training-free methods accelerate decoding without remasking~\citep{kim2026klass,wu2026fast}; our focus is parallel correction of generated tokens.

\paragraph{Contributions.}
Our contributions are summarized as:
\begin{enumerate}
    \item We introduce \method{}, a training-free remasking sampler for MDMs.
Derived from an MCMC perspective, \method{} anchors one-site laws derived from a target-preserving MCMC, with a practical adaptive entropy tilt that is effective specifically at inference time, offering a more probabilistically principled sampler.

    \item We identify two sources of bias in remasking-based inference: drift bias and staleness bias.
Under an ideal denoiser and fixed noise level and entropy cache, the balanced one-site laws yield a target-invariant sequential sweep.
We also derive a one-sweep discrepancy bound that motivates online staleness control.

    \item We empirically validate \method{} on unconditional text generation and downstream tasks covering arithmetic reasoning, factual QA, code generation, and mathematical reasoning.
\method{} achieves state-of-the-art performance in generation quality and sampling efficiency over competitive remasking-based baselines.
\end{enumerate}

\section{Remasking as an MCMC and its Sampling Bias}
\label{sec:background}
We first present the preliminaries on MDMs and the  remasking mechanism.
Then we formulate the correction loop phase of remasking, the main object studied in this paper, as MCMC dynamics, following which we identify two errors: drift and staleness.

\subsection{Remasking MDM as an MCMC Sampling Problem}
\label{sec:frozen-loop-mcmc}

We consider length-$n$ sequence generation over a finite vocabulary $\mathcal V$.
Let $p_{\rm data}$ be the data distribution on $\mathcal V^n$, and let
$X^\star=(X^\star_1,\ldots,X^\star_n)\sim p_{\rm data}$ denote a clean sequence.
Throughout, uppercase letters denote random sequences and lowercase letters denote their realized values.
Masked diffusion models augment the vocabulary with a mask symbol $\m\notin\mathcal V$ and use the state space
\begin{equation*}
    \mathcal X := (\mathcal V\cup\{\m\})^n .
\end{equation*}
For $x=(x_1,\ldots,x_n)\in\mathcal X$, we write $x_{-i}$ for all coordinates except $i$.
We also write $\m^n:=(\m,\ldots,\m)$ for the all-mask sequence.

\paragraph{Preliminaries on MDMs.}
We recall the standard MDM noising construction~\citep{sahoo2024simple,shi2024simplified}.
For $\alpha\in[0,1]$, where $1-\alpha$ is the masking/noise level, the forward process of an MDM forms a partially masked sequence $X^\alpha$ from $X^\star$ by independently setting
\[
    X_i^\alpha =
    \begin{cases}
        X_i^\star, & \text{with probability } \alpha,\\
        \m, & \text{with probability } 1-\alpha .
    \end{cases}
\]
Thus the forward process moves from $X^1=X^\star$ to the terminal all-mask state $X^0=\m^n$ as $\alpha$ decreases from $1$ to $0$.
For each fixed $\alpha$, this process induces the base MDM marginal
\begin{equation}
    \Pi^{\rm base}_\alpha(x)
    :=
    \mathbb P(X^\alpha=x),
    \qquad x\in\mathcal X ,
    \label{eq:base-target}
\end{equation}
where the probability is over both the clean sequence $X^\star\sim p_{\rm data}$ and the independent masking decisions.
In particular, $\Pi^{\rm base}_0$ puts all mass on $\m^n$, while $\Pi^{\rm base}_1=p_{\rm data}$.

Generation reverses this by a backward process: starting from $\m^n$, the sampler increases $\alpha$ and decodes masked coordinates.
Let $p_i(\cdot\mid x,\alpha)$ denote the denoiser distribution used to decode coordinate $i$ when $x_i=\m$.
Under the standard exact-denoiser idealization, this distribution equals the posterior distribution under the forward masking process:
\begin{equation}
    p_i(v\mid x,\alpha)
    =
    \mathbb P\!\left(
        X^\star_i=v
        \mid
        X^\alpha_i=\m,\,
        X^\alpha_{-i}=x_{-i}
    \right),
    \qquad x_i=\m,\; v\in\mathcal V .
    \label{eq:ideal-denoiser-assumption}
\end{equation}
In practice, a well-learned MDM denoiser approximates this posterior.

The family $\{\Pi^{\rm base}_\alpha\}_{\alpha\in[0,1]}$ is the base MDM marginal path from the all-mask point mass to the clean data distribution.
Standard MDM inference aims to follow this path in reverse.
However, practical MDM samplers often decode multiple coordinates in parallel from the same partially masked state, so their distribution can deviate from the intended marginal at the corresponding noise level~\citep{chen2025optimal}.
This motivates the fixed-$\alpha$ remasking loop studied below, where masked coordinates may be decoded and revealed coordinates may be masked again.

\paragraph{Remasking MDM as MCMC Sampling.}
Standard reverse MDM decoding is one-way: once a coordinate is revealed, a decode-only sampler keeps it fixed subsequently.
With parallel decoding, multiple coordinates are predicted from the same partially masked input and a coordinate decoded incorrectly can remain in the sample and influence later predictions, creating the ``locked-in'' problem.
At a fixed $\alpha$, these effects can make the distribution of the sampler's current state differ from the corresponding fixed-noise marginal $\Pi^{\rm base}_\alpha$.

Remasking methods address this issue by allowing revealed coordinates to be revised; ReMDM~\citep{wang2025remasking} is a representative example, which inserts an extra correction loop at a fixed $\alpha$.
A ReMDM-style sampler can be viewed as three stages:
(a) a standard reverse-MDM stage that runs from the initial $\m^n$ to a prescribed noise level $1-\alpha$;
(b) a fixed-$\alpha$ correction loop, in which revealed coordinates may be remasked and masked coordinates may be decoded; and
(c) a final standard reverse-MDM stage that resumes the denoising schedule towards $\alpha=1$.
We \textbf{focus only on stage (b), the fixed-$\alpha$ correction loop}; (a) and (c) are kept as in the base MDM sampler.

During stage (b), $\alpha$ is fixed, so each remask--decode update is a transition on $\mathcal X$, and repeated updates define a {\it Markov chain}.
The MCMC viewpoint is to treat this loop as an MC sampler whose transition probabilities are designed relative to an explicit target distribution.
The natural baseline target is $\Pi^{\rm base}_\alpha$; Section~\ref{sec:target} later introduces the entropy-tilted target used by BReSC.
We next define the coordinate-wise update laws and the full-sequence kernels they induce.

\paragraph{Remasking Policy and Transition Kernel for $x_i$.}
At each coordinate, the two nontrivial moves are decoding a mask and remasking a revealed token.
We define
{\it remasking and decoding policies}
\begin{equation}
     r_i:\{x\in\mathcal X:x_i\neq\m\}\to[0,1],
    \qquad
    d_i:\{x\in\mathcal X:x_i=\m\}\to[0,1],
    \label{eq:policy}
\end{equation}
where $r_i(x)$ is the probability of remasking coordinate $i$ when $x_i\neq\m$, and $d_i(x)$ is the probability of decoding coordinate $i$ when $x_i=\m$.
Given $x$, these policies induce the following law for updating $x_i$:
\begin{equation}
\ell_i(\cdot\mid x)
=
\begin{cases}
(1-r_i(x))\delta_{x_i} + r_i(x)\delta_{\m},
& x_i\neq \m,\\[0.35em]
(1-d_i(x))\delta_{\m} + d_i(x)p_i(\cdot\mid x,\alpha),
& x_i=\m,
\end{cases}
\label{eq:one-site-law}
\end{equation}
where $\delta_z$ denotes a point mass at $z$.
Thus $\ell_i(\cdot\mid x)$ is the distribution of the new value of coordinate $i$ after one local remasking--decoding update.
With $\ell_i$, we define the corresponding {\it Markov kernel} for coordinate $i$, on the full sequence space with all other coordinates fixed:
\begin{equation}
    L_i(x,y)
    =
    \ell_i(y_i\mid x)\,\delta_{x_{-i}}(y_{-i}).
    \label{eq:one-site-kernel}
\end{equation}
Now $L_i$ defines the transition of the single coordinate $i$, and a global transition for all coordinates requires a composition of all $L_i$'s; see below.

\paragraph{Transition Kernel for $x$.}
In an MCMC setting, probably the simplest Markov kernel built from these one-site updates is the {\it fresh sequential sweep kernel},
\begin{equation}
    P
    :=
    L_n\circ L_{n-1}\circ\cdots\circ L_1 .
    \label{eq:fresh-sweep-prelim}
\end{equation}
where $\circ$ denotes Markov-kernel composition: starting from $x$, we apply $L_1$ first, then $L_2$, and so on until $L_n$.
This sequential kernel $P$ is the clean MCMC reference against which we study whether invariance can be achieved.

In practice, however, MDM inference is parallel.
Consequently, the kernel is no longer sequentially sweeping through $L_i$ as in~\eqref{eq:fresh-sweep-prelim}, but instead
\begin{equation}
    \widetilde  P(x,y)
    :=
     \bigotimes_{i=1}^n  \ell_i(y_i\mid x),
    \label{eq:cached-product-prelim}
\end{equation}
which we refer to as a {\it cached parallel sweep}.
Here $\bigotimes_{i=1}^n \ell_i$ denotes the product distribution over $\ell_i$'s.
Equivalently, conditional on $x$, the updated coordinates $Y_i$ are sampled independently with
$Y_i\sim \ell_i(\cdot\mid x)$.
$P$ and $\widetilde P$ use the same one-site laws $\ell_i$'s, but execute them differently: $P$ refreshes the context after each coordinate update, whereas $\widetilde P$ evaluates all coordinates from the same context.

With the formulation above, the rest of the paper studies two questions.
First, how should we choose the remasking--decoding policies $r$ and $d$ so that the sequential sweep kernel $P$
preserves a prespecified target distribution?
Second, after the target is preserved, how large is the discrepancy between the practical parallel $\widetilde P$ and the sequential $P$, and how can it be controlled during inference?

\subsection{Bias I: Drift Bias from Unbalanced Kernels}
\label{sec:background-policy-drift}

The remasking policy \eqref{eq:policy} turns the original denoising distribution $p_i$ into a new one-site kernel $L_i$ through the rates $r_i$ and $d_i$.
For the fixed-$\alpha$ remasking loop, we ask when this kernel preserves a desired MCMC target.
We first ask when the one-site kernel $L_i$ is consistent with a generic target distribution $\Pi$ defined on $\mathcal X$.
For $x\in\mathcal X$, we write $x_i^{\leftarrow a}$ for the sequence obtained by replacing $x_i$ with $a\in\mathcal V\cup\{\m\}$.
Its one-site conditional is
\begin{equation}
    \Pi_i(a\mid x_{-i})
    :=
    \frac{\Pi(x_i^{\leftarrow a})}
    {\sum_{b\in\mathcal V\cup\{\m\}}\Pi(x_i^{\leftarrow b})},
    \qquad a\in\mathcal V\cup\{\m\}.
    \label{eq:generic-one-site-conditional}
\end{equation}

A central route to stationarity in the literature of MCMC is {\bf detailed balance}~\citep{levin2017markov,robert2004monte}.
Specifically in our setting, $L_i$ preserves $\Pi$ if it satisfies the following {\it coordinate-wise detailed-balance equation}:
\begin{equation}
    \Pi(x)L_i(x,y)
    =
    \Pi(y)L_i(y,x),
    \qquad x,y\in\mathcal X.
    \label{eq:local-db-kernel}
\end{equation}
For the one-site law $\ell_i$ in~\eqref{eq:one-site-law}, the only nontrivial moves are between $\m$ and a revealed token.
Thus, by setting $x=(x_1,\ldots, v, \ldots, x_n)$, $y=(x_1,\ldots,\m,\ldots,x_n)$ in~\eqref{eq:local-db-kernel} and plugging in~\eqref{eq:generic-one-site-conditional}, we obtain for any $x_{-i}$ and $v\in\mathcal V$,
\begin{equation}
    \Pi_i(v\mid x_{-i})\,r_i\!\left(x_i^{\leftarrow v}\right)
    =
    \Pi_i(\m\mid x_{-i})\,d_i(x)\,p_i(v\mid x,\alpha).
    \label{eq:mask-token-balance}
\end{equation}

\eqref{eq:mask-token-balance} shows that remasking and decoding cannot be chosen independently: to preserve a target, the remasking rate $r_i$ at the revealed neighbor $x_i^{\leftarrow v}$ must be coupled with the decoding rate $d_i$ at the state $x$.
If~\eqref{eq:mask-token-balance} is violated, the resulting local kernel may preserve a distribution different from the intended target.
We refer to this mismatch as \textbf{drift bias}.

\subsection{Bias II: Staleness Bias from Cached Parallel Sweeps}
\label{sec:background-fresh-cached}

If each $L_i$ satisfies coordinate-wise detailed balance~\eqref{eq:local-db-kernel} with respect to $\Pi$,
then the fresh sequential sweep $P$~\eqref{eq:fresh-sweep-prelim} preserves $\Pi$:

\begin{proposition}[Fresh-sweep invariance]
\label{prop:fresh-sweep-invariance-prelim}
If each $L_i$ satisfies~\eqref{eq:local-db-kernel} with respect to $\Pi$, then the fresh
sweep $P$ in~\eqref{eq:fresh-sweep-prelim} is $\Pi$-invariant.
In addition, if $P$ is irreducible and aperiodic on
$\mathcal X$, then $\Pi$ is the unique stationary distribution
on $\mathcal X$.
\end{proposition}

Under the additional irreducibility and aperiodicity conditions in Proposition~\ref{prop:fresh-sweep-invariance-prelim}, repeated fresh sweeps converge to $\Pi$ from any initial state.
The proof is deferred to Appendix~\ref{app:fresh-proof}.

Practical MDM sampling, however, does not run $P$.
It uses $\widetilde P$ in~\eqref{eq:cached-product-prelim}, where all coordinates are updated in parallel using laws evaluated at the same stale $x$.
Therefore, even when every $L_i$ is balanced, the cached sweep $\widetilde P$ generally differs from the fresh sweep $P$, because the one-site laws in $\widetilde P$ do not see changes made by other coordinates.
{Following the terminology of {\it asynchronous MCMC}~\citep{desa2016rapid}, we call this systematic discrepancy \textbf{staleness bias}.}

\section{Balancing and Staleness Control via \method{}}
\label{sec:method}

\begin{algorithm}[t]
\caption{\method{}: Balanced Remasking with Staleness Control}
\label{alg:balanced_entropy_sampler}
\begin{algorithmic}[1]
\Require pre-trained denoiser $p$, length $n$, timesteps $T$, time grid $\{\tau_t=(T-t)/T\}$, loop interval $(t_{\rm off},t_{\rm on}]$, controller flag $\mathsf{ctrl}$.
\State Initialize $x_0=(\m,\ldots,\m)$, entropy cache $h$, and controller state $\mathcal S$.
\For{$t=1,\ldots,T$}
    \State Run the denoiser at $x_{t-1}$, refresh $h_i$ for currently masked sites and hold it fixed during this loop step.
    \If{$\tau_t\notin(t_{\rm off},t_{\rm on}]$}
        \State Sample $x_{t}$ from the standard MDM laws (standard decoding).
    \Else
        \State Set the entropy-balanced policy by \eqref{eq:entropy-balanced-rates}, and form $\ell_{t,i}(\cdot):=\ell_i(\cdot\mid x_{t-1})$ using~\eqref{eq:one-site-law}.
        \If{$\mathsf{ctrl}$}
            \State $x_{t},\mathcal S\gets
            \Call{OnlineStale}{x_{t-1},\{\ell_{t,i}\}_{i=1}^n,\mathcal S}$.
        \Else
            \State Sample $x_{t,i}\sim \ell_{t,i}(\cdot)$ independently for all $i$.
        \EndIf
    \EndIf
\EndFor
\State \Return $x_T$.
\end{algorithmic}
\end{algorithm}

The previous section separates remasking bias into drift and parallel staleness biases.
We now introduce \method{}, which accordingly has two components:
a \emph{balancing layer} chooses the remasking--decoding policies $r,d$,
and a \emph{staleness-control layer} changes joint coupling to suppress co-updates with larger staleness.
The practical BReSC algorithm is grounded in MCMC principles, with effective estimation and adaptation specifically for inference-time performance.

\subsection{Target Distributions for Balanced Remasking}
\label{sec:target}

This section asks which target to sample from at {\bf inference time}.
Section~\ref{sec:frozen-loop-mcmc} introduced the base target $\Pi^{\rm base}_\alpha$ in~\eqref{eq:base-target}.
This target is the natural MDM marginal at noise level $1 - \alpha$.
At inference time, modifying a model's sampling distribution can improve generation quality, as shown by nucleus sampling, locally typical sampling, and MCMC sampling~\citep{holtzman2020curious,meister2023locally,karan2026reasoning}.
Confidence-based masked decoding similarly uses token reliability to guide generation~\citep{chang2022maskgit,ben2025accelerated}.
We encode an uncertainty-based preference in an explicit {\it entropy-tilted target} and derive target-preserving reference updates.

During sampling, let $h=(h_1,\ldots,h_n)$ be an entropy cache, where $h_i$ is the Shannon entropy of the token marginal distribution $p_i$ conditional on the previous context at coordinate $i$.
For $\beta\ge0$, define  the entropy-tilted target
\begin{equation}
    \Pi^{\rm ent}_{\alpha,h}(x)
    \propto
    \Pi^{\rm base}_{\alpha}(x)
    \exp\left(-\beta\sum_{i:\,x_i \neq \m}h_i\right).
    \label{eq:background-entropy-target-preview}
\end{equation}
Here $\beta$ controls the strength of the entropy tilt and serves as an {\it inverse-temperature} parameter, while $h$ is treated as an external cached vector within the fixed-noise loop.
With $h$ fixed, the tilt favors revealing low-uncertainty coordinates and leaving uncertain ones masked.
For a fixed mask pattern, token values retain their relative probabilities under the base target.
This motivates refining uncertain positions, but target preservation alone does not guarantee better text.
When $\beta=0$, it reduces to the base target $\Pi^{\rm base}_\alpha$.
Given this target, the next subsection derives remasking and decoding rates whose sequential kernel $P$ is target-preserving.

\subsection{Balancing the State-Dependent Policies}
\label{sec:balance}

For a fixed target $\Pi$, Section~\ref{sec:background-policy-drift} shows that removing drift bias amounts to satisfying the detailed-balance condition~\eqref{eq:mask-token-balance} with proper $r_i$ and $d_i$.
The theorem below gives balanced policies for the base target $\Pi^{\rm base}_{\alpha}$ as a reference case and for the entropy-tilted target $\Pi^{\rm ent}_{\alpha,h}$ used by \method{}.

\begin{theorem}[Balanced remasking policies]
\label{thm:balanced-policies}
Assume the ideal-denoiser condition~\eqref{eq:ideal-denoiser-assumption} and fix $\alpha\in(0,1)$.
Let $\kappa_\alpha:=\alpha/(1-\alpha)$.
For the base target $\Pi^{\rm base}_\alpha$, for any $b\in[0,\min\{1,\kappa_\alpha^{-1}\}]$, the policy
\begin{equation}
    r_i\!\left(x_i^{\leftarrow v}\right)=b,
    \qquad
    d_i(x)=\kappa_\alpha b
    \label{eq:base-balanced-rates}
\end{equation}
is well-defined and satisfies the coordinate-wise detailed-balance condition~\eqref{eq:mask-token-balance}.

For the entropy-tilted target $\Pi^{\rm ent}_{\alpha,h}$ with fixed entropy cache $h$, let $\beta_R,\beta_D\ge0$ satisfy $\beta_R+\beta_D=\beta$ for some $\beta\geq 0$.
Then, for any
    $b\in\left[
    0,\,
    \min_{1\le i\le n}
    \min\left\{e^{-\beta_R h_i},\,\kappa_\alpha^{-1}e^{\beta_D h_i}\right\}
    \right]$,
the policy
\begin{equation}
    r_i\!\left(x_i^{\leftarrow v}\right)
    = b e^{\beta_R h_i},
    \qquad
    d_i(x)
    = \kappa_\alpha b e^{-\beta_D h_i}
    \label{eq:entropy-balanced-rates}
\end{equation}
is well-defined and satisfies~\eqref{eq:mask-token-balance}.
\end{theorem}

The proof is in Appendix~\ref{app:balanced-policy-proof}.
The theorem gives the balancing layer of \method{}; by Proposition~\ref{prop:fresh-sweep-invariance-prelim}, the corresponding sequential sweep $P$ is target-invariant.
For the base target $\Pi^{\rm base}_\alpha$, the mask--token odds are controlled only by $\alpha$, so constant $r_i$ and $d_i$ suffice.
For the entropy-tilted target $\Pi^{\rm ent}_{\alpha,h}$, the cached entropy $h_i$ modifies the two rates so that high-entropy revealed coordinates are more likely to be remasked, while high-entropy masked coordinates are less likely to be decoded.

This also clarifies why {\it confidence-guided remasking}, as used in ReMDM~\citep{wang2025remasking} and~\citep{ouyang2026training,wang2025remasking,zhai2026core}, is generally not balanced.
For fixed $x$, the balance equation~\eqref{eq:mask-token-balance} must hold for every token $v$ with the same decoding rate $d_i(x)$.
Confidence-based remasking rates generally vary with $v$, so this consistency need not hold.
Consequently, confidence-based policy does not automatically induce a $P$ whose target is explicitly defined, and can suffer from unwanted drift bias.
By contrast, an {\bf entropy-balanced policy}~\eqref{eq:entropy-balanced-rates} avoids this issue because the cached entropy $h_i$ is a coordinate-level score and is independent of $v$.

Algorithm~\ref{alg:balanced_entropy_sampler} summarizes the {practical implementation} of our entropy-balanced policy within a general MDM, with the flag $\mathsf{ctrl}$ enabling the online staleness controller introduced next.
The sampler is plug-and-play: it requires no retraining and leaves the denoiser distribution $p_i(\cdot\mid x,\alpha)$ unchanged.

\paragraph{Inference-time Adaptation.}
Practical inference-time decoding can improve generation quality by modifying a pretrained model's sampling distribution~\citep{holtzman2020curious,meister2023locally,karan2026reasoning}.
Motivated by this, \method{} uses an entropy-tilted target and refreshes the entropy cache $h$ as generation proceeds.
Intuitively, this lets the target tilt follow the current context.
Theorem~\ref{thm:balanced-policies} is established for a fixed $h$, while refreshing $h$ in practice is a theory-guided adaptation that better captures the evolving target preferred at inference time, as supported by our experiments in Section~\ref{sec:experiments}.
Theorem~\ref{thm:balanced-policies} thus provides a \textbf{local} guarantee of detailed balance for the updates that \method{} constructs \textbf{adaptively} as the preferred target changes.

\subsection{Staleness Bias and Online Control}
\label{sec:staleness_control}

The balanced construction above removes drift bias for the sequential sweep kernel $P$.
However, sequential sampling is too slow for large models, and practical MDM inference uses the parallel sweep $\widetilde P$ in \eqref{eq:cached-product-prelim}.
{We now bound the resulting one-sweep staleness discrepancy between $P$ and $\widetilde P$ and use this bound to motivate an online co-update proxy for controlled parallel execution.}

\subsubsection{Influence View of Cached-Sweep Staleness Bias}
\label{subsec:staleness-influence}

From an MCMC viewpoint, staleness has been studied in asynchronous Gibbs sampling and chromatic Gibbs sampling~\citep{desa2016rapid,terenin2020asynchronous,gonzalez2011parallel}, but existing bounds are often worst-case and difficult to estimate.
Here, we exploit the fact that staleness bias arises when interacting coordinates are updated together.

Past studies suggest that a cached parallel MCMC sweep is close to a fresh sequential sweep when a changed coordinate has little effect on the update law of the other simultaneously changed coordinates.
This motivates the following definition of {\bf expected marginal influence}: for coordinates $i\neq j$, define
\begin{equation}
    A_{ij}(x)
    :=
    \E_{V_j\sim \ell_j(\cdot\mid x)}
    \Big[
    \TV\big(
        \ell_i(\cdot\mid x),
        \ell_i(\cdot\mid x_j^{\leftarrow V_j})
    \big)
    \Big].
    \label{eq:expected-marginal-influence}
\end{equation}
The quantity $A_{ij}(x)$ measures the expected change in the update law at $i$ caused by first updating $j$, automatically discounting rare or low-impact token changes.
It therefore captures the local co-activation cost of updating $i$ and $j$ in the same parallel sweep.
\begin{theorem}[Bound on staleness bias]
\label{thm:one-step-exp}
Let $X^{(0)}=x$, and let $X^{(k)}$ denote the state after the first $k$ coordinates have been updated by the sequential sweep $P$.
Then the discrepancy bound between $P$ as in~\eqref{eq:fresh-sweep-prelim} and $\widetilde P$ as in~\eqref{eq:cached-product-prelim} is as follows:
\begin{equation}
\label{eq:stale-bound}
    \TV\big(\widetilde P(x,\cdot), P(x,\cdot)\big)
    \le
    \sum_{1\le j<i\le n}
    \E\Big[
        A_{ij}\big(X^{(j-1)}\big)
    \Big].
\end{equation}
\end{theorem}
The proof is given in Appendix~\ref{app:one-step-staleness-proof}.
Theorem~\ref{thm:one-step-exp} shows that staleness is costly when strongly dependent coordinates are updated in the same cached sweep.
Unlike classical asynchronous Gibbs bounds based on global worst-case delay or coupling constants~\citep{desa2016rapid,terenin2020asynchronous}, our bound  {deals with a one-sweep discrepancy between $\widetilde P$ and $P$} and more crucially, is {\bf estimable}.

\paragraph{Online Proxy of $A_{ij}$.}
Evaluating $A_{ij}(x)$ exactly requires extra model passes at counterfactual inputs $x_j^{\leftarrow v}$, making it too expensive during inference.
We therefore estimate a tractable online proxy of the influence matrix $A(x) := (A_{ij}(x))_{i,j=1}^n$ without additional counterfactual denoiser passes.
The key idea is that the observed influence can be organized as a {\it Boolean function} of which coordinates change: each coordinate either changes or stays fixed, and its Fourier expansion~\citep{o2014analysis} provides a natural first-order pairwise proxy for $A_{ij}(x)$.
Appendix~\ref{app:online-proxy} gives the full derivation and the higher-order residual.
During inference, we maintain an exponential-moving-average estimate $\widehat A^{(1)}_t$ of this proxy and form $W_t$ by symmetrizing and normalizing its entrywise magnitude.
$W_t$ is the only object passed to the controller below.
Therefore, \method{} uses a computationally efficient proxy for the interactions in Theorem~\ref{thm:one-step-exp}.
In Appendix~\ref{app:controller_diagnostics}, we show numerically that this proxy helps the controller choose simultaneous updates with lower interaction costs.

\subsubsection{Online Optimization for Staleness Control}
\label{subsec:online-staleness-control}

Our staleness bound suggests that, at each diffusion step, we should avoid changing highly coupled coordinates simultaneously; see Figure~\ref{fig:two-inconsistencies}.
This can be formulated as a decision-making problem over which tokens are changed in the current parallel sweep.
Let $C\in\{0,1\}^n$ denote the binary change pattern, where $C_i=1$ means that coordinate $i$ changes.
A deterministic choice of $C$ is often too restrictive, so we instead choose a distribution $\mu$ over all $2^n$ possible change patterns.

The key constraint is that this joint choice must preserve the one-coordinate transition marginals of the balanced law.
Let $\sigma_{t,i}:=1-\ell_i(x_{t,i}\mid x_t)$ be the marginal probability that coordinate $i$ changes under $\ell_i(\cdot\mid x_t)$.
We require $ \E_{C\sim\mu}[C_i]=\sigma_{t,i}$ for all $i$.
When $C_i=1$, we sample the new value from the move-only law proportional to
$\ell_i(a\mid x_t)\mathbf 1\{a\neq x_{t,i}\}$.

With $W_t$ defined in the last subsection, for a change pattern $c\in\{0,1\}^n$, we define its staleness cost as $ s_t(c):=\sum_{1\le i<j\le n} W_{t,ij}c_i c_j .$
This cost penalizes simultaneous changes of highly coupled coordinates.
We choose $\mu$ by solving the following \textbf{KL-regularized online optimization} problem
\begin{equation}
\label{eq:kl-staleness-control}
\begin{aligned}
    \min_{\mu\in\Delta(\{0,1\}^n)} \quad
    \E_{C\sim\mu}\big[s_t(C)\big]
    +
    \lambda^{-1}\KL(\mu\|\nu_t),
    \qquad \mathrm{s.t.}\,\,
    \E_{C\sim\mu}[C_i]=\sigma_{t,i},\,\, i=1,\dots,n ,
\end{aligned}
\end{equation}
where $\lambda>0$ and $\nu_t(c):=\prod_{i=1}^n\sigma_{t,i}^{c_i}(1-\sigma_{t,i})^{1-c_i}$ is the independent baseline law induced by the balanced policy in Section~\ref{sec:balance}.
The objective favors low-staleness joint update patterns, while the constraints preserve the coordinate-wise balanced transition law.

\paragraph{Primal--dual solution.}
Optimizing~\eqref{eq:kl-staleness-control} directly over the $2^n$-dimensional distribution $\mu$ is too expensive during inference.
Instead, we note that its Lagrangian dual offers a cleaner solution.
With a dual variable $\theta\in\mathbb R^n$ for the marginal constraints, since~\eqref{eq:kl-staleness-control} is convex, strong duality \citep{boyd2004convex} ensures that~\eqref{eq:kl-staleness-control} is equivalent to solving $\max_{\theta\in\mathbb{R}^n}
    \min_{\mu\in\Delta(\{0,1\}^n)}
    \mathcal{L}(\mu,\theta),$
where $ \mathcal{L}(\mu,\theta)=\KL(\mu\|\nu_t)+\lambda\,\E_{\mu}[s_t(C)]-\theta^\top\bigl(\E_{\mu}[C]-\sigma_t\bigr)$ is the Lagrangian.
The inner minimization over $\mu$ has the closed-form solution
\[
    \mu_\theta(c)
    =
    \frac{\nu_t(c)\exp\{\theta^\top c-\lambda s_t(c)\}}
    {Z_t(\theta)},
    \qquad
    Z_t(\theta)
    =
    \sum_{c\in\{0,1\}^n}
    \nu_t(c)\exp\{\theta^\top c-\lambda s_t(c)\}.
\]
When $s_t(c)=\sum_{i<j}W_{t,ij}c_ic_j$, this is a binary Gibbs law: large $W_{t,ij}$ penalizes co-activating influential pairs, while $\theta$ enforces the desired one-site move probabilities.
Plugging the inner solution back gives the $n$-dimensional dual problem
\[
    \min_{\theta\in\mathbb R^n}
    F_t(\theta)
    :=
    \log Z_t(\theta)-\theta^\top\sigma_t .
\]
We solve this by a subsampled Newton method, with $\theta$ warm-started from the previous diffusion step; see Appendix~\ref{app:binary-gibbs} for details.
Staleness control is summarized in \textsc{OnlineStale} (Algorithm~\ref{alg:controller_sample}).

\begin{algorithm}[t]
\caption{\textsc{OnlineStale}: Online Staleness Controller}
\label{alg:controller_sample}
\begin{algorithmic}[1]
\Require Current state $x$; balanced one-site laws $\{\ell_i(\cdot\mid x)\}_{i=1}^n$; controller state $\mathcal S=(\widehat A^{(1)},\theta,\lambda)$.
\State Set $\sigma_i \gets 1-\ell_i(x_i\mid x),$ for $i=1,\ldots,n .$
\State For each $\sigma_i>0$, define $ q_i(a):=\ell_i(a\mid x)\1\{a\neq x_i\}/{\sigma_i},\,\, a\in\mathcal V\cup\{\m\};$ coordinates with $\sigma_i=0$ are fixed.
\State Approximately solve the online optimization~\eqref{eq:kl-staleness-control} using the warm-started dual variable $\theta$.
\State Sample a binary change pattern $C\sim\mu_\theta$.
\State Set $y_i=x_i$ when $C_i=0$, and $y_i=Z_i$ with $Z_i\sim q_i(\cdot)$ when $C_i=1$.
\State Store the updated $\theta$ in $\mathcal S$.
\State \Return $y,\mathcal S$.
\end{algorithmic}
\end{algorithm}

\FloatBarrier
\section{Experiments}
\label{sec:experiments}

We evaluate \method{} on unconditional text generation and downstream language-modeling benchmarks.
Our goal is to test whether the theoretically motivated balance and staleness-control mechanisms translate into practical gains for MDM inference.

\subsection{Unconditional Text Generation}

\noindent
\begin{minipage}{0.50\linewidth}
We first evaluate unconditional text generation using the pretrained MDM checkpoint of \citet{sahoo2024simple}, trained on OpenWebText (OWT) \citep{gokaslan2019openwebtext} with the GPT-2 tokenizer \citep{radford2019language}.
Following \citet{pillutla2021mauve,wang2025remasking}, we generate $5000$ independent samples of length $n=1024$ and vary the number of sampling steps $T\in\{128,256,512,1024\}$.
We report MAUVE \citep{pillutla2021mauve}, generative perplexity (PPL) computed by a GPT-2-large oracle \citep{radford2019language}, and entropy.
\end{minipage}\hfill
\begin{minipage}{0.47\linewidth}
\captionsetup{type=figure}
\centering
\includegraphics[width=\linewidth,trim=27bp 14bp 9bp 11bp,clip]{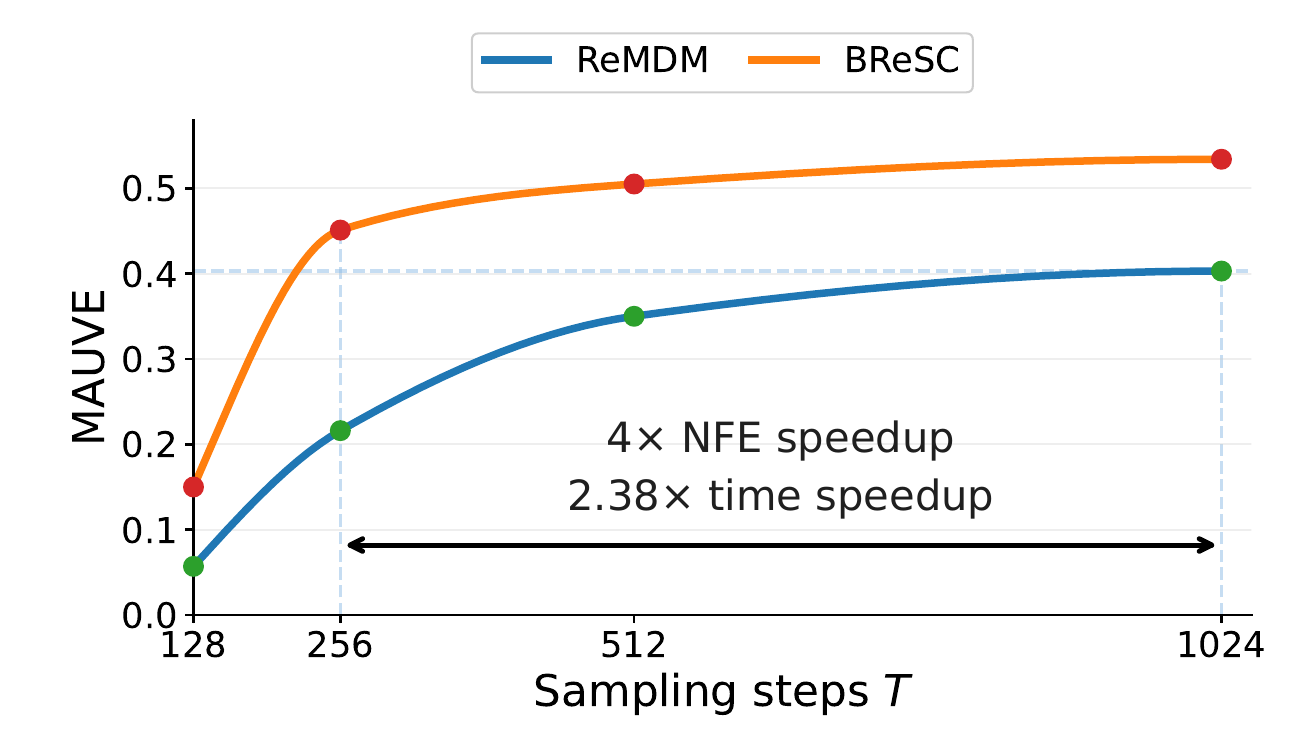}
\caption{BReSC reaches the ReMDM $T=1024$ MAUVE level with $4\times$ fewer steps and $2.38\times$ less time.}
\label{fig:mauve_speedup}
\end{minipage}
\par\smallskip

As noted in prior work~\citep{zheng2024masked,wang2025remasking}, PPL alone can be misleading for MDMs, since low perplexity may coexist with reduced diversity or repetitive generations.
We therefore use MAUVE as the primary metric, as it measures distributional similarity while balancing quality and diversity \citep{pillutla2021mauve,wang2025remasking}.
We use results from \citet[Table~1]{wang2025remasking} for MDM, ReMDM, and MDLM with the forward--backward (FB)~\citep{campbell2022continuous} or discrete flow matching (DFM)~\citep{gat2024discrete} corrector.
We follow the public ReMDM decoding, remasking-loop, and evaluation protocol~\citep{wang2025remasking}, replacing only the sampler with \method{}; Appendix~\ref{app:owt-details} gives the settings.

\paragraph{Results.}
Table~\ref{tab:main_results_v2} shows that \method{} substantially improves both generation quality and efficiency.
At an equal budget, \method{} improves MAUVE over ReMDM by $2.63\times$ and $2.09\times$ for $T=128,256$, respectively.
\method{} at $T=256$ achieves MAUVE $0.451$, exceeding ReMDM's $0.403$ at $T=1024$ with {\bf one quarter as many sampling steps}; see Figure~\ref{fig:mauve_speedup}.
Against vanilla MDM, the MAUVE improvement ranges from $10.0\times$ to $19.6\times$ across all $T$.
Notably, \method{} also outperforms a recent training-based baseline PRISM~\citep{kim2025fine} on MAUVE for every $T$, despite requiring no additional adapter training.
Finally, \method{} consistently improves over \method{} without staleness control in both MAUVE and PPL, confirming the practical value of Algorithm~\ref{alg:controller_sample}.
Appendix~\ref{sec:ablation_remdm_cap_controller} also applies Algorithm~\ref{alg:controller_sample} to ReMDM, showing that staleness control alone can improve inference.

We also note that Algorithm~\ref{alg:controller_sample} adds the computational overhead of solving~\eqref{eq:kl-staleness-control}, where \method{} takes $1.84\times$ the ReMDM time per sample; see Table~\ref{tab:owt_wall_clock}, Appendix~\ref{sec:owt_wall_clock}.
For comparable MAUVE, timings from separate runs give an estimated $2.38\times$ wall-clock speedup for optimized \method{} at $T=256$ versus ReMDM at $T=1024$ (Figure~\ref{fig:mauve_speedup} and Appendix~\ref{sec:owt_wall_clock}).
This estimated net gain supports \method{}'s practical value despite its overhead; optimizing the solver for speed remains future work.

To assess the benefit of our balanced design~\eqref{eq:mask-token-balance} beyond entropy-based remasking alone, we compare with an {\it unbalanced variant of \method{}} that retains the same entropy-based remasking but breaks~\eqref{eq:mask-token-balance}.
The gains in MAUVE and PPL support the balanced design; see Appendix~\ref{sec:ablation_entropy_decode}.

\begin{table}[ht]
\centering
\caption{Unconditional text generation on OpenWebText.
We report MAUVE (higher is better), generative perplexity (PPL, lower is better), and entropy as a diversity diagnostic across different sampling steps $T$.
The primary comparison is among training-free samplers; PRISM$^\dagger$ is included as a training-based reference.
Best results are in \textbf{bold}; second best are \underline{underlined}.
}
\label{tab:main_results_v2}
\begin{tabular*}{\linewidth}{@{\extracolsep{\fill}}l*{12}{@{}c}@{}}
\toprule
& \multicolumn{4}{c}{MAUVE $\uparrow$}
& \multicolumn{4}{c}{PPL $\downarrow$}
& \multicolumn{4}{c}{Entropy} \\
\cmidrule(lr){2-5} \cmidrule(lr){6-9} \cmidrule(lr){10-13}
Method / $T=$
& 128 & 256 & 512 & 1024
& 128 & 256 & 512 & 1024
& 128 & 256 & 512 & 1024 \\
\midrule
MDM
& 0.015 & 0.023 & 0.031 & 0.042
& 61.5 & 55.8 & 53.0 & 51.3
& 5.52 & 5.49 & 5.48 & 5.46 \\
MDLM+FB
& 0.064 & 0.084 & 0.100 & 0.133
& 42.8 & 39.6 & 37.1 & 33.8
& 5.44 & 5.41 & 5.38 & 5.35 \\
MDLM+DFM
& 0.041 & 0.144 & 0.211 & 0.254
& 37.9 & 26.5 & 23.3 & 21.7
& 5.31 & 5.26 & 5.23 & 5.20 \\
ReMDM
& 0.057 & 0.216 & 0.350 & 0.403
& 42.5 & 30.5 & 21.1 & 28.6
& 5.43 & 5.34 & 5.21 & 5.38 \\
\method{} (no SC)
& \underline{0.119} & \underline{0.368} & \underline{0.490} & \underline{0.496}
& \underline{29.2} & \underline{16.8} & \underline{15.3} & \underline{12.0}
& 5.40 & 5.32 & 5.24 & 5.13 \\
\method{}
& \textbf{0.150} & \textbf{0.451} & \textbf{0.505} & \textbf{0.534}
& \textbf{28.9} & \textbf{16.5} & \textbf{15.1} & \textbf{11.6}
& 5.39 & 5.32 & 5.22 & 5.11 \\
\midrule
PRISM$^\dagger$
& 0.118 & 0.294 & 0.423 & 0.527
& 21.5 & 18.0 & 16.4 & 15.3
& 5.18 & 5.15 & 5.12 & 5.10 \\
\bottomrule
\end{tabular*}
\par\smallskip
\parbox{\linewidth}{\raggedright
$^\dagger$PRISM is training-based and requires additional adapter training;
{all other methods are training-free.}}
\end{table}

\FloatBarrier
\subsection{Downstream Benchmark with LLMs}

We evaluate downstream performance using LLaDA-8B-Instruct~\citep{nie2025large} with \method{} as its remasking sampler.
We benchmark on Countdown~\citep{gandhi2024stream,ye2024beyond}, TruthfulQA~\citep{lin2022truthfulqa}, HumanEval~\citep{chen2021evaluating}, GSM8K~\citep{cobbe2021training}, and MATH~\citep{hendrycks2021measuring}, covering arithmetic planning, factual question answering, code generation, and mathematical reasoning.
We report pass@1 for Countdown, HumanEval, and GSM8K (under both flexible and restricted matching protocols) and accuracy for MATH.
For TruthfulQA, we report ROUGE scores~\citep{lin2004rouge}.
We follow the setup of ReMDM~\citep{wang2025remasking} for Countdown and TruthfulQA with generation length $n=32$; and~\citet{schiff2026learn} for HumanEval, GSM8K, and MATH, using generation length $n=256$ with block diffusion of size $32$; see Appendices~\ref{app:llada_details} and~\ref{app:llada_results}.

\paragraph{Results.}
Table~\ref{tab:main_downstream_results} shows that \method{} consistently improves downstream performance over vanilla LLaDA and LLaDA+ReMDM.
Compared with ReMDM, \method{} improves Countdown by $5.3$ points, HumanEval by $7.3$ points, and MATH by $0.92$ points.
On GSM8K, the gains are $1.7$ points under flexible extraction and $8.3$ under restricted extraction.
For space reasons, we report the comparison with six additional training-free samplers, which are not necessarily remasking-based, in Table~\ref{tab:training_free_comparison} of Appendix~\ref{app:training_free_comparison}.
\method{} achieves the highest pass@1 on HumanEval and under both GSM8K scoring protocols.

\begin{table}[ht]
\centering
\caption{Downstream performance of LLaDA-8B-Instruct with different remasking samplers.
We report pass@1 for Countdown, HumanEval, and GSM8K, $\Delta$ROUGE-1/2/L for TruthfulQA, and accuracy for MATH.
For GSM8K, results are reported as flexible / restricted.}
\label{tab:main_downstream_results}
\begin{tabular*}{\linewidth}{@{\extracolsep{\fill}}lccccc}
\toprule
\textbf{Method}
& \textbf{Countdown}
& \textbf{TruthfulQA}
& \textbf{HumanEval}
& \textbf{GSM8K}
& \textbf{MATH} \\
\midrule
LLaDA
& 45.5
& 26.9 / 29.8/ 27.0
& 39.6
& 77.3 / 39.1
& 32.92 \\
LLaDA+ReMDM
& 46.0
& 28.7/ 31.2 / 28.8
& 39.0
& 78.7 / 40.3
& 33.18 \\
LLaDA+\method{}
& \textbf{51.3}
& \textbf{29.1}/ \textbf{31.6}/ \textbf{29.2}
& \textbf{46.3}
& \textbf{80.4} / \textbf{48.6}
& \textbf{34.10} \\
\bottomrule
\end{tabular*}
\end{table}

\section{Conclusion}
We introduced \method{}, a training-free and plug-and-play parallel sampler for MDM inference.
The central message of this work is that remasking should not be viewed only as a heuristic editing mechanism, {but as a sampling procedure from an MCMC viewpoint.}
From this perspective, we identified drift bias and staleness bias as two key obstacles in existing remasking samplers, and showed that \method{} provides control over both of them.
\method{} improves both unconditional generation and downstream LLM benchmarks, demonstrating that principled sampling design can yield practical gains.
These results suggest that classical principles from MCMC and optimization can provide a useful foundation for the next generation of discrete diffusion inference methods.

\FloatBarrier

\subsection*{AI use statement}
We used generative AI tools to assist with portions of the code, generate some figures, check mathematical proofs, and improve the clarity and style of the manuscript.
The authors ran, tested, and manually inspected the AI-assisted code, carefully reviewed the figures and compared them with the underlying results or intended content, and independently verified the mathematical arguments.
The authors reviewed the AI-assisted work and take responsibility for the final content of this paper, including its text, claims, code, and figures.



\bibliography{references}
\bibliographystyle{plainnat}

\tableofcontents

\appendix
\addtocontents{toc}{\protect\newpage}

\section{Related Work}

\paragraph{Discrete and masked diffusion language models.}
Our work builds on discrete diffusion models~\citep{austin2021structured,campbell2022continuous,lou2023discrete}, with a focus on masked diffusion language models.
MaskGIT~\citep{chang2022maskgit} introduced iterative parallel decoding from masked states, while MDLM~\citep{sahoo2024simple} and recent large-scale models such as LLaDA and Dream~\citep{nie2025large,ye2025dream} show that masked diffusion can scale to language modeling.
Recent work further improves decode-only inference through sequence-level energy verification~\citep{xu2024energy}, entropy-based unmasking~\citep{ben2025accelerated}, and learned diffusion paths~\citep{peng2026planner}.
These methods mainly operate through forward generation, where revealed tokens are typically not revised.

\paragraph{Training-free remasking and test-time refinement.}
A closely related line of work introduces inference-time remasking or revocation, allowing revealed tokens to be regenerated.
ReMDM~\citep{wang2025remasking}, the most relevant baseline to our work, proposes a training-free remasking sampler with heuristic schedules and demonstrates inference-time scaling.
Other training-free decoding rules include backtracking-enhanced remasking for code generation~\citep{dong2025saber}, self-correction for multimodal masked diffusion~\citep{ouyang2026training}, revokable wide-in/narrow-out decoding~\citep{hong2025wide}, and context-sensitive remasking~\citep{zhai2026core}.
Some training-free refinement methods also use additional guidance or computation, including reward-guided iterative refinement~\citep{lee2025effective}, Doob $h$-transform-inspired process reward modeling for token ordering~\citep{bu2026dprm}, and trajectory-aware entropy steering~\citep{saini2026tabes}.
Compared with these methods, \method{} is a direct training-free sampler for pretrained MDMs, without additional reward models or task-specific guidance.

\paragraph{Training-based correction and refinement.}
Another line of work improves refinement by modifying the model or training objective.
Informed correctors~\citep{zhao2024informed} learn quantities useful for identifying erroneous tokens, while PRISM~\citep{kim2025fine} fine-tunes the model with a self-correction loss to distinguish confidence from correctness.
Other methods train auxiliary correction, soft-masking, guidance, anchoring, or path-planning mechanisms~\citep{huang2025don,schiff2026learn,hersche2025softmasked,meshchaninov2025guided,rout2025anchored,peng2026planner}.
In contrast, \method{} leaves the pretrained MDM unchanged and modifies only the inference sampler.

\paragraph{Predictor-corrector and MCMC perspectives.}
Correction steps are standard in continuous diffusion, where predictor-corrector samplers use MCMC-like moves to improve intermediate samples~\citep{song2020score}.
For discrete data, related ideas have been developed through continuous-time Markov-chain formulations~\citep{campbell2022continuous}, informed correctors~\citep{zhao2024informed}, and discrete flow matching~\citep{gat2024discrete}.
For autoregressive models, \citet{karan2026reasoning} use MCMC to sample from sharpened sequence distributions and improve reasoning without retraining.
Our work brings the MCMC viewpoint to remasking in MDMs through balanced local transitions and staleness-controlled parallel updates.

\paragraph{Parallel and approximate MCMC.}
Asynchronous Gibbs sampling studies how stale information affects sampling bias and convergence~\citep{desa2016rapid,terenin2020asynchronous}.
Noisy MCMC analyzes approximate transition kernels relative to an exact reference~\citep{alquier2016noisy}.
Our analysis specializes this perspective to cached parallel remasking: it bounds the discrepancy from a fresh sequential sweep and motivates a controller that reduces interactions between simultaneous updates.

\section{Proofs and Additional Derivations}
\label{app:proofs}

\subsection{Proof of Proposition~\ref{prop:fresh-sweep-invariance-prelim}}
\label{app:fresh-proof}
\begin{proof}
If $L_i$ satisfies coordinate-wise detailed balance, then for every full state $y\in\mathcal X$,
\begin{equation}
    \sum_x \Pi(x)L_i(x,y)
    =
    \sum_x \Pi(y)L_i(y,x)
    =
    \Pi(y)\sum_x L_i(y,x)
    =
    \Pi(y).
\end{equation}
Thus each $L_i$ is $\Pi$-invariant.
A composition of $\Pi$-invariant kernels is $\Pi$-invariant, so
$P=L_n\circ\cdots\circ L_1$ preserves $\Pi$.
If $P$ is also irreducible and aperiodic on the finite state space $\mathcal X$, then the standard finite-state Markov-chain convergence theorem applies.
Since $\Pi$ is invariant and has full support on $\mathcal X$, it is the unique stationary distribution of $P$, and
$\delta_xP^m$ converges to $\Pi$ in total variation for every $x\in\mathcal X$.
\end{proof}

\subsection{Proof of Theorem~\ref{thm:balanced-policies}}
\label{app:balanced-policy-proof}

\begin{proof}
We prove a slightly more general balancing rule and then specialize it to the two targets used by \method{}.
Fix a coordinate $i$, a masked state $x$ with $x_i=\m$, and a token $v\in\mathcal V$.
The one-site kernel $L_i$ only has nontrivial moves between the masked state $x$ and its revealed neighbor $x_i^{\leftarrow v}$; all other detailed-balance equations are either self-transitions or have zero transition probability in both directions.
Thus coordinate-wise detailed balance~\eqref{eq:local-db-kernel} is equivalent to
\begin{equation}
    \Pi\!\left(x_i^{\leftarrow v}\right)
    r_i\!\left(x_i^{\leftarrow v}\right)
    =
    \Pi(x)d_i(x)p_i(v\mid x,\alpha).
    \label{eq:app-full-state-balance}
\end{equation}
Dividing both sides by the common normalizer over the fiber $\{x_i^{\leftarrow a}:a\in\mathcal V\cup\{\m\}\}$ gives the conditional form
\begin{equation}
    \Pi_i(v\mid x_{-i})
    r_i\!\left(x_i^{\leftarrow v}\right)
    =
    \Pi_i(\m\mid x_{-i})
    d_i(x)p_i(v\mid x,\alpha),
    \label{eq:app-conditional-balance}
\end{equation}
which is exactly~\eqref{eq:mask-token-balance}.
Whenever $p_i(v\mid x,\alpha)>0$, this can also be written as
\begin{equation}
    d_i(x)
    =
    \Gamma_i^\Pi(x,v)
    r_i\!\left(x_i^{\leftarrow v}\right),
    \qquad
    \Gamma_i^\Pi(x,v)
    :=
    \frac{\Pi_i(v\mid x_{-i})}{\Pi_i(\m\mid x_{-i})}
    \frac{1}{p_i(v\mid x,\alpha)} .
    \label{eq:app-general-gamma}
\end{equation}
This is the general design constraint: $d_i(x)$ is a single scalar attached to the masked state, so the right-hand side must be independent of the candidate value $v$.

For the base target, the ideal-denoiser assumption and independent masking imply
\begin{equation}
    \Pi^{\rm base}_{\alpha,i}(\m\mid x_{-i})=1-\alpha,
    \qquad
    \Pi^{\rm base}_{\alpha,i}(v\mid x_{-i})
    =\alpha p_i(v\mid x,\alpha).
    \label{eq:app-base-conditional}
\end{equation}
Hence
\begin{equation}
    \Gamma_i^{\Pi^{\rm base}_\alpha}(x,v)
    =\frac{\alpha}{1-\alpha}
    =\kappa_\alpha,
    \label{eq:app-base-gamma}
\end{equation}
which does not depend on $v$.
Substituting the base policy~\eqref{eq:base-balanced-rates} into~\eqref{eq:app-conditional-balance} gives
\[
    \Pi^{\rm base}_{\alpha,i}(v\mid x_{-i}) b
    =
    \Pi^{\rm base}_{\alpha,i}(\m\mid x_{-i})
    \kappa_\alpha b p_i(v\mid x,\alpha),
\]
so the balance condition holds.
A sufficient feasibility condition is $0\le b\le \min\{1,\kappa_\alpha^{-1}\}$.

For the entropy-tilted target, the cache $h$ is fixed during the balancing step.
The tilt contributes no coordinate-$i$ factor when $x_i=\m$, and contributes $e^{-\beta h_i}$ when $x_i=v$.
Therefore
\begin{equation}
    \frac{\Pi^{\rm ent}_{\alpha,h,i}(v\mid x_{-i})}
         {\Pi^{\rm ent}_{\alpha,h,i}(\m\mid x_{-i})}
    =
    \kappa_\alpha e^{-\beta h_i}p_i(v\mid x,\alpha),
    \qquad
    \Gamma_i^{\Pi^{\rm ent}_{\alpha,h}}(x,v)
    =
    \kappa_\alpha e^{-\beta h_i}.
    \label{eq:app-ent-gamma}
\end{equation}
Using the entropy-balanced policy~\eqref{eq:entropy-balanced-rates},
\begin{align*}
    \Pi^{\rm ent}_{\alpha,h,i}(v\mid x_{-i})
    r_i\!\left(x_i^{\leftarrow v}\right)
    & =
    \Pi^{\rm ent}_{\alpha,h,i}(\m\mid x_{-i})
    \kappa_\alpha e^{-\beta h_i}p_i(v\mid x,\alpha)
    b e^{\beta_R h_i} \\
    & =
    \Pi^{\rm ent}_{\alpha,h,i}(\m\mid x_{-i})
    \kappa_\alpha b e^{-\beta_D h_i}p_i(v\mid x,\alpha) \\
    & =
    \Pi^{\rm ent}_{\alpha,h,i}(\m\mid x_{-i})
    d_i(x)p_i(v\mid x,\alpha),
\end{align*}
where the second equality uses $\beta_R+\beta_D=\beta$.
Thus~\eqref{eq:mask-token-balance} holds for the entropy-tilted target.
A sufficient feasibility condition is
\[
    0\le b\le
    \min_{1\le i\le n}\min\{e^{-\beta_R h_i},\,\kappa_\alpha^{-1}e^{\beta_D h_i}\}.
\]
If $p_i(v\mid x,\alpha)=0$, then the base and entropy-tilted targets also assign zero conditional mass to the revealed value $v$, so the same balance equations hold trivially.
\end{proof}

\subsection{Proof of Theorem~\ref{thm:one-step-exp}}
\label{app:one-step-staleness-proof}
\begin{proof}
Fix the initial snapshot $x$.
For each coordinate $i$, define the stale one-site kernel
\[
    \bar L_i^x(s,y)
    :=
    \ell_i(y_i\mid x)\,\delta_{s_{-i}}(y_{-i}),
\]
which updates coordinate $i$ using the law evaluated at the fixed snapshot $x$, while leaving all other coordinates of the current state $s$ unchanged.
Then
\[
    \delta_x P=\delta_x L_1L_2\cdots L_n,
    \qquad
    \delta_x\widetilde P=\delta_x \bar L_1^x\bar L_2^x\cdots \bar L_n^x,
\]
where the products follow the execution order in~\eqref{eq:fresh-sweep-prelim}.

By a telescoping expansion and contraction of total variation under Markov kernels,
\begin{align*}
    \TV\big(P(x,\cdot),\widetilde P(x,\cdot)\big)
    &\le
    \sum_{i=1}^n
    \Big\|
    \delta_x L_1\cdots L_{i-1}(L_i-\bar L_i^x)
    \Big\|_{\TV} \\
    &\le
    \sum_{i=1}^n
    \E\Big[
    \TV\big(\ell_i(\cdot\mid X^{(i-1)}),\ell_i(\cdot\mid x)\big)
    \Big],
\end{align*}
where $X^{(i-1)}$ is the fresh-sweep state after the first $i-1$ coordinate updates.

For each $i$, apply the triangle inequality along the fresh trajectory from $X^{(0)}=x$ to $X^{(i-1)}$:
\[
    \TV\big(\ell_i(\cdot\mid X^{(i-1)}),\ell_i(\cdot\mid x)\big)
    \le
    \sum_{j=1}^{i-1}
    \TV\big(\ell_i(\cdot\mid X^{(j)}),\ell_i(\cdot\mid X^{(j-1)})\big).
\]
Conditioned on $X^{(j-1)}=z$, the $j$th fresh update draws $V_j\sim\ell_j(\cdot\mid z)$ and sets $X^{(j)}=z_j^{\leftarrow V_j}$.
Hence
\[
    \E\Big[
    \TV\big(\ell_i(\cdot\mid X^{(j)}),\ell_i(\cdot\mid X^{(j-1)})\big)
    \mid X^{(j-1)}=z
    \Big]
    =
    A_{ij}(z).
\]
Combining the last two displays gives
\[
    \TV\big(\widetilde P(x,\cdot),P(x,\cdot)\big)
    \le
    \sum_{1\le j<i\le n}
    \E\Big[A_{ij}\big(X^{(j-1)}\big)\Big],
\]
which proves the claim.
\end{proof}

\section{Online Influence Proxy and Staleness Controller}\label{app:online}
The controller needs a pairwise estimate of how much one token update changes another token's update law.
We first derive this estimate from independent cached sweeps, then describe its warm-up calibration and use in the sampler.
Throughout this appendix, $A_{ij}(x)$ denotes the exact influence, $A^{(1)}_{ij}(x)$ its first-order approximation, and $\widehat A^{(1)}_{t,ij}$ the running estimate.
The controller uses $W_t$, a symmetric, nonnegative normalization of this estimate.

\subsection{Online Proxy of \texorpdfstring{$A_{ij}$}{Aij}}
\label{app:online-proxy}

Section~\ref{subsec:staleness-influence} uses a running graph $\widehat A^{(1)}_t$ rather than the exact influence matrix $A(x_t)$.
We derive an estimator for this graph and identify the higher-order interactions omitted by the approximation.

The exact influence $A_{ij}(x)$ in~\eqref{eq:expected-marginal-influence} is not practical to evaluate directly during inference, since it requires counterfactual local-law evaluations after possible updates at coordinate $j$.
Instead, we record which coordinates change during a cached sweep and how much each local update law changes.
A Fourier expansion of the resulting function on binary change patterns separates pairwise effects from higher-order interactions~\citep[Chapter~1]{o2014analysis}.

Fix a state $x\in\mathcal X$ and draw a cached proposal $Y\sim\widetilde P(x,\cdot)$.
For each coordinate $m$, define
\[
    \chi_m:=\1\{Y_m\neq x_m\},
    \qquad
    \sigma_m(x):=1-\ell_m(x_m\mid x),
    \qquad
    \Delta_i(x,Y):=\TV\big(\ell_i(\cdot\mid x),\ell_i(\cdot\mid Y)\big).
\]
Under the cached product sweep, the change indicators $\chi_m$ are independent Bernoulli variables with means $\sigma_m(x)$.
For a change pattern $c$, let
\[
    \phi_i^x(c)
    :=
    \E\big[\Delta_i(x,Y)\mid \chi=c, x\big],
    \qquad c\in\{0,1\}^n .
\]
Here $\phi_i^x(c)$ is the expected change in the local law at $i$, conditional on the change pattern $c$.
We derive the estimator for coordinates with $0<\sigma_m(x)<1$; deterministic coordinates are fixed and omitted.
Since $\phi_i^x$ is a function on a finite Boolean cube, it admits the orthogonal expansion under the product Bernoulli measure,
\begin{equation}
    \phi_i^x(c)
    =
    \sum_{S\subseteq\{1,\ldots,n\}}
    \beta_{i,S}(x)
    \prod_{m\in S}(c_m-\sigma_m(x)).
    \label{eq:orth-expansion}
\end{equation}
For each subset $S$, write the rescaled coefficient as
\[
    \mathcal A_{i;S}(x)
    :=
    \beta_{i,S}(x)
    \prod_{m\in S}\sigma_m(x).
\]

\begin{theorem}[Staleness decomposition and one-sweep estimator]
\label{thm:augmented-staleness}
Fix $i\neq j$ and assume $0<\sigma_j(x)<1$.
The expected influence in~\eqref{eq:expected-marginal-influence} decomposes as
\begin{equation}
    A_{ij}(x)=\sum_{r=1}^n A^{(r)}_{ij}(x),
    \qquad
    A^{(r)}_{ij}(x)
    :=
    (-1)^{r-1}
    \sum_{\substack{S\subseteq\{1,\ldots,n\}:\\ j\in S,\ |S|=r}}
    \mathcal A_{i;S}(x).
    \label{eq:order-decomposition}
\end{equation}
In particular, the first-order graph is
\[
    A^{(1)}_{ij}(x)=\mathcal A_{i;\{j\}}(x).
\]
Moreover, the one-sweep score
\begin{equation}
    Z^{(1)}_{ij}(x,Y)
    :=
    \Delta_i(x,Y)
    \frac{\chi_j-\sigma_j(x)}{1-\sigma_j(x)}
    \label{eq:first-order-influence-estimator}
\end{equation}
satisfies
\[
    \E\big[Z^{(1)}_{ij}(x,Y)\mid x\big]
    =
    A^{(1)}_{ij}(x).
\]
\end{theorem}

\begin{proof}
Let $e_j\in\{0,1\}^n$ denote the pattern in which only coordinate $j$ changes.
Under the cached product law, conditioning on $\chi=e_j$ makes the new value at $j$ distributed according to the move-only law induced by $\ell_j(\cdot\mid x)$, while all other coordinates remain fixed.
Since $\phi_i^x(0)=0$, the definition in~\eqref{eq:expected-marginal-influence} gives
\[
    A_{ij}(x)
    =
    \sigma_j(x)\big(\phi_i^x(e_j)-\phi_i^x(0)\big).
\]
Substituting~\eqref{eq:orth-expansion}, all terms with $j\notin S$ cancel in the difference.
For any surviving set $S$ with $j\in S$, the contribution is
\[
    \sigma_j(x)\,\beta_{i,S}(x)
    \prod_{m\in S\setminus\{j\}}(-\sigma_m(x))
    =
    (-1)^{|S|-1}\mathcal A_{i;S}(x).
\]
Grouping terms by $|S|=r$ proves~\eqref{eq:order-decomposition}.

It remains to show unbiasedness of~\eqref{eq:first-order-influence-estimator}.
Taking expectations and using~\eqref{eq:orth-expansion},
\[
    \E\left[
    \Delta_i(x,Y)
    \frac{\chi_j-\sigma_j}{1-\sigma_j}
    \mid x
    \right]
    =
    \sum_S \beta_{i,S}(x)
    \E\left[
    \prod_{m\in S}(\chi_m-\sigma_m)
    \frac{\chi_j-\sigma_j}{1-\sigma_j}
    \right],
\]
where we suppress the argument $x$ in $\sigma_m$.
Independence of the Bernoulli indicators implies that every term vanishes except $S=\{j\}$.
For $S=\{j\}$,
\[
    \E\left[\frac{(\chi_j-\sigma_j)^2}{1-\sigma_j}\right]
    =
    \frac{\sigma_j(1-\sigma_j)}{1-\sigma_j}
    =
    \sigma_j.
\]
Thus the expectation equals
\[
    \beta_{i,\{j\}}(x)\sigma_j(x)
    =
    \mathcal A_{i;\{j\}}(x)
    =
    A^{(1)}_{ij}(x).
\]
\end{proof}

The estimator in~\eqref{eq:first-order-influence-estimator} gives a stochastic approximation to the pairwise component of the influence graph under the product cached proposal assumed in the theorem.
The higher-order terms in~\eqref{eq:order-decomposition} represent multi-coordinate interactions.
The controller retains this pairwise graph to keep estimation and optimization tractable during inference.

\subsection{Warm-up calibration of the influence graph}
\label{app:warmup-calibration}

The unbiasedness statement in Theorem~\ref{thm:augmented-staleness} relies on the proposal being an independent cached product sweep.
We therefore separate graph measurement from controlled sampling.
Let
\[
    \mathcal I_{\rm loop}:=\{t:\tau_t\in(t_{\rm off},t_{\rm on}]\}
\]
be the remasking-loop indices, and let the first
\[
    K_{\rm warm}:=\operatorname{round}\!\left(\rho_{\rm warm}|\mathcal I_{\rm loop}|\right)
\]
loop steps be the warm-up steps.
During these warm-up steps the controller is deliberately disabled.
Given $x_{t-1}$, we form the balanced one-site laws $\{\ell_{t,i}\}_{i=1}^n$ and sample
\[
    Y_t\sim \widetilde P_t(x_{t-1},\cdot)
    :=\bigotimes_{i=1}^n \ell_{t,i}(\cdot\mid x_{t-1}),
    \qquad x_t=Y_t.
\]
Since $Y_t$ is sampled from the product sweep, the indicators
\[
    \chi_{t,i}=\1\{Y_{t,i}\neq x_{t-1,i}\}
\]
are conditionally independent Bernoulli variables with means
\[
    \sigma_{t,i}=1-\ell_{t,i}(x_{t-1,i}\mid x_{t-1}).
\]
Hence the score in~\eqref{eq:first-order-influence-estimator} is conditionally unbiased for $A^{(1)}_{ij}(x_{t-1})$ on the warm-up data stream.

On warm-up data, we update the running influence graph by
\begin{equation}
    \widehat A^{(1)}_{t+1}
    =
    (1-\eta_t)\widehat A^{(1)}_t+
    \eta_t Z^{(1)}_t.
    \label{eq:update_A}
\end{equation}
The term $\Delta_i(x_{t-1},Y_t)$ also requires the local law at the proposed state $Y_t$.
The next denoiser evaluation can provide this law, allowing the graph update to use a one-step delay without extra counterfactual model queries.

After warm-up, the controller uses the calibrated graph to sample a dependent change pattern $C\sim\mu_\theta$.
These correlated proposals no longer satisfy the independence assumption of Theorem~\ref{thm:augmented-staleness}, so its unbiasedness guarantee applies only to the warm-up samples.
If the implementation continues to update $\widehat A^{(1)}$ after control is activated, those post-activation updates are a smoothed tracking heuristic rather than an unbiased estimator under Theorem~\ref{thm:augmented-staleness}.

\subsection{Full sampler with warm-up calibration and integrated controller}
\label{app:full-warmup-algorithm}

Algorithm~\ref{alg:full_warmup_controller} is the expanded appendix version of Algorithm~\ref{alg:balanced_entropy_sampler}.
It first uses cached product sweeps to estimate the influence graph, then uses the controller to sample dependent update patterns.

\begin{algorithm}[t]
\caption{Full \method{} sampler with warm-up calibration and integrated controller}
\label{alg:full_warmup_controller}
\begin{algorithmic}[1]
\Require pre-trained denoiser $p$, length $n$, timesteps $T$, time grid $\{\tau_t=(T-t)/T\}$, loop interval $(t_{\rm off},t_{\rm on}]$, controller flag $\mathsf{ctrl}$, warm-up fraction $\rho_{\rm warm}\in[0,1]$, controller parameters $(\lambda,\eta_t)$.
\State Initialize $x_0=(\m,\ldots,\m)$, entropy cache $h$, influence estimate $\widehat A^{(1)}_0=0$, dual variable $\theta_0=0$, and loop counter $k_{\rm loop}=0$.
\State Set $\mathcal I_{\rm loop}\gets\{t:\tau_t\in(t_{\rm off},t_{\rm on}]\}$ and $K_{\rm warm}\gets\operatorname{round}\!\left(\rho_{\rm warm}|\mathcal I_{\rm loop}|\right)$.
\For{$t=1,\ldots,T$}
    \State Run the denoiser at $x_{t-1}$; refresh $h_i$ for currently masked sites and hold it fixed during this loop step.
    \If{$\tau_t\notin(t_{\rm off},t_{\rm on}]$}
        \State Sample $x_t$ from the standard MDM laws.
    \Else
        \State $k_{\rm loop}\gets k_{\rm loop}+1$ and $\mathsf{warm}_t\gets(k_{\rm loop}\le K_{\rm warm})$.
        \State Set the entropy-balanced policy by~\eqref{eq:entropy-balanced-rates}, and form $\ell_{t,i}(\cdot):=\ell_i(\cdot\mid x_{t-1})$ using~\eqref{eq:one-site-law}.
        \State Set $\sigma_{t,i}\gets1-\ell_{t,i}(x_{t-1,i}\mid x_{t-1})$ for $i=1,\ldots,n$.
        \If{$\neg\mathsf{ctrl}$ or $\mathsf{warm}_t$}
            \State Sample an independent cached proposal $Y_{t,i}\sim\ell_{t,i}(\cdot)$ for all $i$, and set $x_t\gets Y_t$.
            \If{$\mathsf{ctrl}$ and $\mathsf{warm}_t$}
                \State Record $\chi_{t,i}=\1\{Y_{t,i}\neq x_{t-1,i}\}$ and $\sigma_{t,i}$; update $\widehat A^{(1)}$ with the warm-up score $Z_t^{(1)}$ in~\eqref{eq:first-order-influence-estimator} and~\eqref{eq:update_A}.
            \EndIf
        \Else
            \State Symmetrize and normalize $|\widehat A^{(1)}|$ to obtain $W_t$.
            \State For each $\sigma_{t,i}>0$, define $q_{t,i}(a):=\ell_{t,i}(a)\1\{a\neq x_{t-1,i}\}/\sigma_{t,i}$; coordinates with $\sigma_{t,i}=0$ are fixed.
            \State Using warm-started $\theta$, approximately solve the dual of~\eqref{eq:kl-staleness-control} and sample $C\sim\mu_\theta$ from the binary Gibbs law.
            \Statex \begin{center}\hspace{\algorithmicindent}$\displaystyle
                \mu_\theta(c)\propto
                \prod_i\sigma_{t,i}^{c_i}(1-\sigma_{t,i})^{1-c_i}
                \exp\!\left\{\theta^\top c-\lambda\sum_{i<j}W_{t,ij}c_ic_j\right\}.$
                \end{center}
            \State Set $x_{t,i}\gets x_{t-1,i}$ if $C_i=0$; otherwise sample $Z_{t,i}\sim q_{t,i}(\cdot)$ and set $x_{t,i}\gets Z_{t,i}$.
            \State Store the updated $\theta$; any graph refresh after this point is a smoothed tracking heuristic, not an unbiased warm-up estimate.
        \EndIf
    \EndIf
\EndFor
\State \Return $x_T$.
\end{algorithmic}
\end{algorithm}

\subsection{Subsampled Newton Method}
\label{app:binary-gibbs}
This subsection gives the implementation details for the solver used in line~3 of Algorithm~\ref{alg:controller_sample}.
The key point is that the controller changes only the joint distribution of the binary gate $C$; once $C_i=1$, the token value is still sampled from the move-only one-site law $q_i$ in Algorithm~\ref{alg:controller_sample}.
Approximate gate calibration can change the realized one-site transition marginals, even though the conditional token law $q_i$ is unchanged.

\paragraph{Proxy-cost guarantee.}
Fix $W_t$, $\sigma_t$, and $\lambda>0$, and let $\mu_t^\star$
be an exact minimizer of~\eqref{eq:kl-staleness-control}.
Since the independent baseline $\nu_t$ satisfies the marginal
constraints and $D_{\mathrm{KL}}(\nu_t\Vert\nu_t)=0$, optimality gives
\[
\mathbb{E}_{C\sim\mu_t^\star}\!\left[s_t(C)\right]
+\lambda^{-1}D_{\mathrm{KL}}(\mu_t^\star\Vert\nu_t)
\le
\mathbb{E}_{C\sim\nu_t}\!\left[s_t(C)\right].
\]
Thus exact optimization does not increase the modeled co-update
cost relative to independent sampling, while preserving the
prescribed change probabilities.
This is a guarantee for the exact proxy optimization, not a
guarantee of reduced total-variation discrepancy for the controlled
kernel.
The finite-sweep implementation approximates this solution;
its marginal-calibration diagnostic is described below.

\textbf{Construction of the controller graph.}
The controller uses the running first-order graph $\widehat A^{(1)}_t$ from Appendix~\ref{app:online-proxy}.
For each edge of the attention graph, we average the magnitudes of the two directional estimates,
\[
    B_{t,ij}
    :=\frac{1}{2}\bigl(|\widehat A^{(1)}_{t,ij}|+|\widehat A^{(1)}_{t,ji}|\bigr),
    \qquad
    B_{t,ii}:=0.
\]
We set all other weights to zero and let $M_t$ be the largest edge weight in the batch.
If $M_t>0$, we set
\[
    W_{t,ij}=B_{t,ij}/M_t,
\]
and otherwise set $W_t=0$.
This gives a symmetric nonnegative matrix with zero diagonal and maximum off-diagonal entry at most one.

\textbf{Binary Gibbs law.}
For fixed $W_t$, $\sigma_t$, $\lambda$, and dual vector $\theta$, the gate distribution used by the controller is
\[
    \mu_\theta(c)
    \propto
    \prod_{i=1}^n \sigma_{t,i}^{c_i}(1-\sigma_{t,i})^{1-c_i}
    \exp\left\{ \theta^\top c-\lambda\sum_{i<j}W_{t,ij}c_ic_j \right\},
    \qquad c\in\{0,1\}^n .
\]
Equivalently, for a nondegenerate coordinate $0<\sigma_{t,i}<1$, the one-coordinate conditional is
\[
    \Pr_{\mu_\theta}(C_i=1\mid C_{-i})
    =
    \left[
    1+\exp\left\{-\left(
        \log\frac{\sigma_{t,i}}{1-\sigma_{t,i}}
        +\theta_i
        -\lambda\sum_{j\neq i}W_{t,ij}C_j
    \right)\right\}
    \right]^{-1}.
\]
Coordinates with $\sigma_{t,i}=0$ or $\sigma_{t,i}=1$ are fixed deterministically and are omitted from the Gibbs and Newton systems.

\textbf{Blocked Gibbs sampler.}
At the first controlled step, we greedily color the union of the interaction graphs in the batch using at most eight colors.
We visit positions in decreasing order of degree, assigning each the first color unused by its neighbors or the first color if all eight are in use.
We reuse the resulting blocks throughout the trajectory.
A full Gibbs sweep visits the blocks in order and resamples the coordinates within each block in parallel using the gate state just before that block update.
When the blocks form a proper coloring of the current graph, this is exact chromatic Gibbs.
Otherwise, the blocked updates are approximate.

\textbf{Sub-sampled Newton steps.}
The dual objective $F_t(\theta)=\log Z_t(\theta)-\theta^\top\sigma_t$ from Section~\ref{subsec:online-staleness-control} satisfies
\[
    \nabla F_t(\theta)=\E_{\mu_\theta}[C]-\sigma_t,
    \qquad
    \nabla^2 F_t(\theta)=\operatorname{Cov}_{\mu_\theta}(C).
\]
A measurement pass runs the blocked Gibbs sampler and estimates the mean $\widehat m$ and covariance $\widehat H$ of $C$ from the collected gate samples.
A correction pass then applies the sub-sampled Newton-style update
\[
    \delta=(\widehat H+\gamma I)^{-1}(\sigma_t-\widehat m),
    \qquad
    \theta \leftarrow \theta +0.5\,\mathrm{clip}(\delta,-5,5),
\]
where clipping is coordinate-wise and $\gamma>0$ is a small ridge for numerical stability.
This is a sub-sampled Newton method: the mean and covariance are estimated from Gibbs samples rather than by enumerating the $2^n$ gate patterns.
In practice, we apply a diagonal approximation to the covariance in this update, using only the estimated marginal variances for computational efficiency.

\textbf{Initialization, warm starts, and budgets.}
The first controlled diffusion step uses the mean-field initialization
\[
    \theta^{\rm mf}_{t,i}
    =\lambda\sum_{j\neq i}W_{t,ij}\sigma_{t,j},
\]
which cancels the average repulsive field in the conditional logit.
Later controlled steps warm-start $\theta$ from the previous diffusion step.
For OpenWebText, the controller budget is $T_{\rm burn}=20$, $T_{\rm measure}=200$, $T_{\rm final}=20$, and \texttt{newton\_passes}=2.
At each controlled step, we run $T_{\rm burn}$ burn-in sweeps once.
Each of the two Newton-style passes then uses $T_{\rm measure}$ sweeps to estimate $\widehat m$ and $\widehat H$ and applies one correction.
After the final correction, we run $T_{\rm final}$ additional Gibbs sweeps and use the last sample as the binary change pattern in Algorithm~\ref{alg:controller_sample}.

\textbf{Marginal-calibration diagnostic.}
The exact optimizer of~\eqref{eq:kl-staleness-control} preserves the gate marginals by construction.
The practical implementation is approximate because it uses finite Gibbs sampling, blocked updates, and finitely many correction passes.
We monitor this approximation by
\[
    \epsilon_{{\rm marg},t}
    :=\max_i\left|\widehat{\E}_{\mu_\theta}[C_i]-\sigma_{t,i}\right|,
\]
where $\widehat{\E}_{\mu_\theta}$ is estimated from the measurement samples.
We do not make a numerical marginal-error claim unless this diagnostic is explicitly reported.

\subsection{Evaluating the influence proxy on OpenWebText}
\label{app:controller_diagnostics}
Theorem~\ref{thm:one-step-exp} motivates avoiding simultaneous updates of positions that strongly affect one another.
BReSC uses a first-order Fourier proxy to estimate these interactions from denoiser calls already made during generation.
To test whether the proxy helps choose which tokens to update together, we replayed the controller on 36 saved OpenWebText contexts.
We drew 512 sets of updates per context, resetting the controller state before each draw.
We compared them with independent updates that change each token at the same observed frequency.
Under this comparison, any change in cost comes from which tokens update together.
For each pair, the cost is its interaction weight times the probability that both tokens change in the same sweep.
We sum this cost over pairs.

We scored the update choices in two ways.
First, we used the same proxy weights as the controller.
Second, we estimated the interactions again with extra denoiser calls.
In each context we selected 16 positions, including both masked and revealed tokens, using a mix of random selection and high proxy weight.
We changed one token at a time, with two candidate changes per position, and measured how each change affected the update distributions at the other positions.
We weighted these effects by the probability of changing the source position and averaged the two directions of each pair.
This estimates the expected influence in Theorem~\ref{thm:one-step-exp} on 120 selected pairs per context.
We then scored the same update choices using these weights.

\begin{table}[H]
\centering
\caption{Weighted cost of simultaneous updates on saved OpenWebText contexts.
The independent comparison matches the controller's observed update frequency at each position.}
\label{tab:proxy_update_cost}
\begin{tabular}{@{}p{0.34\linewidth}rrrr@{}}
\toprule
Weights used to score the updates & Independent & Controller & Reduction & 95\% interval \\
\midrule
Inference-time weights, all pairs & $86.69445$ & $67.24425$ & $22.44\%$ & $[19.29,25.36]\%$ \\
Weights from extra calls, selected pairs & $0.35681$ & $0.34540$ & $3.34\%$ & $[0.85,5.81]\%$ \\
\bottomrule
\end{tabular}
\end{table}

The cost fell by $22.44\%$ under the controller's own weights and by $3.34\%$ on selected pairs under weights estimated with extra calls.
The first reduction is computed from the mean costs.
The second averages relative reductions, giving equal weight to each saved trajectory.
The intervals resample saved trajectories.
The second result shows that the proxy guides the controller toward update combinations with less measured interference on the selected pairs.

\section{Additional Experimental Details}
\label{app:experiments_additional}

\subsection{Unconditional Text Generation}
\label{app:owt-details}

We summarize the OpenWebText unconditional generation setup in
Tables~\ref{tab:owt-repro-main}--\ref{tab:owt-repro-eval}.
Both \method{} variants use the same pretrained checkpoint, tokenizer, sequence length, reference set, and outer sampling schedule.
BReSC (no SC) uses the entropy-weighted policy, while BReSC enables the full warm-up/controller schedule in Algorithm~\ref{alg:full_warmup_controller}.

Following the public ReMDM implementation~\citep{wang2025remasking}, we use the outer time grid $t_0,\ldots,t_T=\mathrm{linspace}(1,10^{-5},T+1)$ with $\Delta t=(1-10^{-5})/T$.
The remasking loop is active for $t_{\rm off}<t\leq t_{\rm on}$, with $t_{\rm on}=0.55$, $t_{\rm off}=0.05$, and $\alpha(t_{\rm on})=0.9$.
Generation starts from an all-mask sequence of length $1024$, does not stop early at EOS, and ends with argmax denoising at the final small timestep.
Decoded tokens use nucleus sampling with $p=0.9$, no top-$k$ truncation, and fp64 Gumbel sampling.

\begin{table}[tb]
\centering
\caption{Main reproducibility settings for OpenWebText unconditional generation.}
\label{tab:owt-repro-main}
\begin{tabular}{>{\raggedright\arraybackslash}p{0.25\linewidth}>{\raggedright\arraybackslash}p{0.68\linewidth}}
\hline
\textbf{Item} & \textbf{Setting} \\
\hline
Checkpoint &
Public MDLM/ReMDM checkpoint \texttt{mdlm.ckpt} from the upstream release of
\citet{sahoo2024simple}; no additional training is used. \\

Model architecture &
Small DDiT; sequence length $1024$, hidden size $768$, $12$ transformer blocks,
$12$ attention heads, conditioning dimension $128$, dropout $0.1$, untied embeddings. \\

Tokenizer &
HuggingFace GPT-2 tokenizer.
GPT-2 vocabulary size is $50257$; the diffusion mask token
uses \texttt{mask\_index}$=50257$. \\

Generation length &
Fixed length $1024$.
Generation starts from the all-mask sequence and does not stop early at EOS.
The final residual noise is removed by argmax denoising at the final small timestep. \\

Sampling budgets &
$T\in\{128,256,512,1024\}$.
For each \method{} variant and each $T$, we generate $5000$ samples. \\

Batch size &
Default generation batch size is $20$; smaller batch sizes are used when needed to fit memory. \\

Reference corpus &
HuggingFace \texttt{openwebtext}, split \texttt{train[-100000:]}.
We shuffle the validation
loader with \texttt{valid\_seed=42} and use the first $5000$ reference blocks. \\

Reference preprocessing &
Documents are tokenized and packed into $1024$-token blocks, then decoded back to strings using
\texttt{tokenizer.batch\_decode}.
We do not apply additional empty-document filtering,
duplicate removal, language filtering, or special-token postprocessing. \\

Time grid &
$t_0,\ldots,t_T=\mathrm{linspace}(1,10^{-5},T+1)$ with
$\Delta t=(1-10^{-5})/T$. \\

Remasking interval &
The remasking loop is active for $t_{\rm off}<t\leq t_{\rm on}$ with
$t_{\rm on}=0.55$, $t_{\rm off}=0.05$, and $\alpha(t_{\rm on})=0.9$, following
the ReMDM protocol~\citep{wang2025remasking}. \\

Decoding randomness &
Decoded tokens are sampled with nucleus sampling using $p=0.9$ and no top-$k$ truncation.
Categorical samples are drawn using fp64 Gumbel sampling. \\

Baselines &
MDM, MDLM+FB, MDLM+DFM, and ReMDM use the same checkpoint, tokenizer, sequence length, and sampling budgets.
PRISM numbers are copied from~\citet{kim2025fine} \\
\hline
\end{tabular}
\end{table}

\begin{table}[t]
\centering
\caption{BReSC and staleness-controller settings for OpenWebText generation.}
\label{tab:owt-repro-controller}
\begin{tabular}{>{\raggedright\arraybackslash}p{0.25\linewidth}>{\raggedright\arraybackslash}p{0.68\linewidth}}
\hline
\textbf{Item} & \textbf{Setting} \\
\hline
BReSC (no SC) &
Uses the entropy-weighted policy, but samples all coordinates in parallel.
The staleness controller is disabled. \\

BReSC &
Uses the same policy as BReSC (no SC), but enables the full warm-up/controller schedule in Algorithm~\ref{alg:full_warmup_controller} during the remasking loop. \\

Entropy target parameter &
$\beta_D=1/8=0.125$,
$\beta_R=1.0$ and $\beta=1.125$.
The code uses decode temperature $\tau_D=8$, with $\beta_D=1/\tau_D$.\\

Controller strength &
$\lambda=50$. \\

Warm-up fraction &
$\rho_{\rm warm}=0.3$. \\

Remasking budget scale &
$\sigma_{\max}=\min\{(1-\alpha)/\alpha,\,
n_M/\max(n_U,1),\,1\}$, where $n_M,n_U$ count masked
and revealed positions.
At $\alpha=0.9$, the nominal
ceiling is $1/9\approx0.111$. \\

Controller activation &
The controller is active only inside the remasking loop and only after a $30\%$ loop warm-up defined by $\rho_{\rm warm}$.
This corresponds to $19$, $38$, $77$, and $154$ warm-up steps for
$T=128,256,512,1024$, respectively. \\

Weight normalization &
Max normalization. \\

Binary sampler &
Each Gibbs sweep visits up to eight blocks obtained by greedy graph coloring (Appendix~\ref{app:binary-gibbs}). \\

Dual calibration &
Warm-started sampled Newton calibration with mean-field initialization at the first controlled step; $2$ measure/correct passes; coordinate-wise correction clipping to $\pm 5$; damping factor $0.5$. \\

Controller budget &
Each controlled step uses $20$ burn-in sweeps, two measure/correct passes of $200$ sweeps each, and $20$ final sweeps ($440$ sweeps in total).
\\
\hline
\end{tabular}
\end{table}

\paragraph{Evaluation protocol.}
For MAUVE, PPL, and entropy, we use the same OpenWebText evaluation pipeline as the public
ReMDM codebase~\citep{wang2025remasking}\footnote{
\url{https://github.com/kuleshov-group/remdm}
}.
In particular, the reference-set construction, GPT-2 tokenizer decoding, MAUVE feature model,
PPL oracle, and empirical token-entropy computation are kept unchanged; our experiments only
replace the remasking sampler used to generate the samples.
We report the published MDM, MDLM+FB, MDLM+DFM, and ReMDM results from \citet{wang2025remasking} and the published PRISM results from \citet{kim2025fine}.

\begin{table}[t]
\centering
\caption{Evaluation and implementation details for OpenWebText generation.}
\label{tab:owt-repro-eval}
\begin{tabular}{>{\raggedright\arraybackslash}p{0.25\linewidth}>{\raggedright\arraybackslash}p{0.68\linewidth}}
\hline
\textbf{Item} & \textbf{Setting} \\
\hline
Evaluation protocol &
Same OpenWebText metric-computation pipeline as the public ReMDM implementation:
reference-set construction, GPT-2 tokenizer decoding, MAUVE computation, PPL computation,
and empirical token entropy are kept unchanged. \\
MAUVE &
Computed using \texttt{mauve-text} with GPT-2-large features, maximum text length $1024$,
batch size $8$, device id $0$, and seed $42$.
MAUVE compares the $5000$ generated strings
against the same $5000$ OpenWebText reference strings. \\

PPL &
Computed using HuggingFace \texttt{gpt2-large}.
Generated samples are re-tokenized to maximum
length $1024$.
We compute token-count-weighted cross-entropy over generated samples only and
then exponentiate.
PPL batch size is $8$. \\

Entropy &
Mean per-sequence empirical unigram token entropy, in nats, computed over fixed-length generated
token rows. \\

Hardware &
Experiments are conducted on NVIDIA H100 80GB GPUs. \\

Software &
Python~3.9, CUDA toolkit \texttt{cuda-nvcc}~12.4.99 with
\texttt{pytorch-cuda}~12.1, Transformers~4.38.2,
Datasets~2.18.0, and \texttt{mauve-text}~0.4.0. \\
\hline
\end{tabular}
\end{table}

\subsection{Downstream Benchmarks on LLaDA}\label{app:llada_details}

We reuse the open-source LLaDA-8B-Instruct model \citep{nie2025large} for all downstream experiments.
Following \citet{wang2025remasking} and the instructions of their codebase\footnote{\url{https://github.com/guanghanwang/ReMDM-LLaDA}}, we evaluate LLaDA with remasking samplers through the lm-evaluation-harness interface.
All methods use the same pretrained model and differ only in the inference-time sampler.

For Countdown and TruthfulQA, we follow the short-answer setup of
\citet{wang2025remasking}: the maximum generation length is $32$, the number of
sampling steps is $32$, and the block size is $32$.
For Countdown, we use the
4-shot \texttt{countdown3} task and evaluate on $256$ synthetic three-number
Countdown questions.
We generate $10$ answers per question and report pass@1 and
pass@10 using the task checker.
For TruthfulQA, we use the generation benchmark
with the fixed six-demonstration prompt (therefore 6-shot) from the ReMDM-LLaDA codebase and
evaluate on $817$ validation questions.
We report $\Delta$ROUGE-1,
$\Delta$ROUGE-2, and $\Delta$ROUGE-L \citep{lin2004rouge}, computed as the difference between ROUGE
against correct answers and ROUGE against incorrect answers.
For both Countdown
and TruthfulQA, we repeat the experiments with $20$ random seeds and report the
mean; error bars denote the standard deviation across seeds.

For HumanEval, GSM8K, and MATH, which require longer generations, we mainly follow the codebase setup of ProSeCo\footnote{\url{https://github.com/yair-schiff/proseco}} \citep{schiff2026learn}.
We set up the vanilla LLaDA experiments without additional samplers (ReMDM or \method{}) using the open-source codebase provided by \citet{nie2025large}\footnote{\url{https://github.com/ML-GSAI/LLaDA}}.
The vanilla LLaDA configuration uses temperature-zero token
selection.
We report point estimates for HumanEval, GSM8K, and MATH;
no statistical significance tests are reported.
We use generation
length $256$, $256$ sampling steps, and block size $32$, following the block diffusion set-up \citep{arriola2025block} with the same configuration as in \citet{schiff2026learn}.
HumanEval is evaluated
zero-shot in the standard completion format; we use the raw HumanEval prompt
without the chat template and truncate completions with the task stop strings
before execution.
We report pass@1.
GSM8K is evaluated with $5$ in-context examples (5-shot) on all $1319$ test questions, and MATH with $4$ in-context examples on all $5{,}000$ test questions across seven subjects.
We report exact-match pass@1 for GSM8K under both the flexible extraction and restricted extraction filters from the evaluation harness and accuracy for MATH using \texttt{math\_verify}.
To reduce wall-clock time, GSM8K is sharded across multiple RTX A6000
GPUs and merged before scoring.

For ReMDM, we use the LLaDA-adapted ReMDM-loop sampler of \citet{wang2025remasking} in the open-source codebase\footnote{\url{https://github.com/guanghanwang/ReMDM-LLaDA}}.
Specifically, for each block of 32 tokens, whenever 28 tokens have been decoded, we will enable the ReMDM loop: for another 32 steps we remask $k$ tokens that had the lowest confidence score and unmask $k$ tokens based on their confidence.
For Countdown and TruthfulQA, we follow \citet{wang2025remasking} and set $k=1$ and $k=4$ respectively.
For HumanEval and GSM8K, we follow the choice in \citet{schiff2026learn} and set $k=2$ for both tasks.

For our \method{}, we replace the confidence-based
remasking rule with our entropy-balanced remasking rule.
The main hyperparameters
of our sampler are the proposal-support threshold $q$ (which truncates the tail of $p_i$ when computing the entropy $h_i$) and the remasking capacity $k$ (the same role as in ReMDM above).
We use $q=0.85,k=3$ for Countdown, $q=0.75,k=6$ for TruthfulQA,
$q=0.70,k=1$ for HumanEval, $q=0.65,k=3$ for GSM8K, and $q=0.85,k=6$ for MATH.
\paragraph{Hyperparameter selection protocol.}
\label{app:hyperparameter_protocol}
The reported $q$ and $k$ values were selected using
benchmark-specific evaluations.
Tables~\ref{tab:countdown_ablation}--\ref{tab:math_ablation}
report local sensitivity around the selected configurations,
varying one parameter while holding the other fixed.
These tables document local robustness rather than held-out
hyperparameter selection.

All downstream experiments are run
on NVIDIA RTX A6000 GPUs.

\section{Additional Experimental Results}
\subsection{Unconditional Text Generation}

\subsubsection{Entropy-weighted versus uniform decoding}
\label{sec:ablation_entropy_decode}

To assess the contribution of the decoding-rate design beyond entropy-based remasking scores, we retain the same entropy-based remasking scores and replace the entropy-weighted decoding rates with a uniform rate across masked positions.
The staleness controller is disabled in both arms.
We evaluate the two policies with $5000$ samples at each budget $T\in\{16,32,64,128\}$.
Table~\ref{tab:entropy_decode_ablation} reports both arms from this dedicated ablation, separately from the main comparison in Table~\ref{tab:main_results_v2}.

At $T=128$, \method{} (no SC) improves PPL from $29.5$ to $27.2$ and MAUVE from $0.120$ to $0.146$ relative to uniform decoding.
Both metrics also improve at $T=64$ and $T=32$.
At $T=16$, both policies produce poor samples and have the same reported MAUVE, indicating that neither is effective at this very small budget.
These results support the contribution of the paired remasking and decoding-rate design beyond the remasking scores alone.

\begin{table}[ht]
\centering
\caption{Entropy-weighted versus uniform decoding on OpenWebText, with $5000$ samples per policy and budget.
Both policies use the same entropy-based remasking scores and disable staleness control.
The uniform-decode variant assigns the same decoding rate to every masked position.}
\label{tab:entropy_decode_ablation}
\begin{tabular}{ccccc}
\toprule
& \multicolumn{2}{c}{PPL $\downarrow$} & \multicolumn{2}{c}{MAUVE $\uparrow$} \\
\cmidrule(lr){2-3}\cmidrule(lr){4-5}
$T$ & \method{} (no SC) & Uniform decode & \method{} (no SC) & Uniform decode \\
\midrule
128 & \textbf{27.2} & 29.5 & \textbf{0.1460} & 0.1200 \\
64  & \textbf{43.2} & 47.4 & \textbf{0.0245} & 0.0209 \\
32  & \textbf{97.4} & 107.1 & \textbf{0.0063} & 0.0057 \\
16  & 610.5 & 610.6 & 0.0044 & 0.0044 \\
\bottomrule
\end{tabular}
\end{table}

We also compare two extra position-selection policies on OpenWebText at $T=128$ with the controller off and on.
EU keeps entropy-weighted remasking and uses uniform decoding.
UU uses uniform rates for both.
Table~\ref{tab:policy_controller_ablation} reports EU and UU, with $5{,}000$ generations per setting.

\begin{table}[ht]
\centering
\caption{Uniform-rate variants on OpenWebText at $T=128$.
Each cell reports MAUVE ($\uparrow$) / PPL ($\downarrow$).}
\label{tab:policy_controller_ablation}
\begin{tabular}{lcc}
\toprule
Policy & Controller off & Controller on \\
\midrule
EU & $0.120 / 29.5$ & $0.110 / 29.2$ \\
UU & $0.026 / 54.9$ & $0.026 / 55.6$ \\
\bottomrule
\end{tabular}
\end{table}

\subsubsection{Wall-clock cost and controller overhead}
\label{sec:owt_wall_clock}

We separately measure generation time per sample on the same NVIDIA A100 GPU at $T=1024$, averaging over $20$ samples for each method.
Table~\ref{tab:owt_wall_clock} reports seconds per sample for ReMDM, \method{} without staleness control, and full \method{} including its controller.
Without the controller, \method{} adds approximately $9\%$ to the generation time per sample relative to ReMDM ($16.2$ versus $14.8$ seconds per sample).
Full \method{} takes $27.3$ seconds per sample, or approximately $1.84\times$ the ReMDM time at the same sampling budget.
These measurements quantify per-sample overhead at equal $T$; the sampling-step reductions in Figure~\ref{fig:mauve_speedup} are a separate comparison.
\begin{table}[ht]
\centering
\caption{Generation time per sample on an NVIDIA A100 at $T=1024$, averaged over $20$ samples per method.
Full \method{} includes the controller cost.
Relative time is normalized to ReMDM.}
\label{tab:owt_wall_clock}
\begin{tabular}{lcc}
\toprule
Method & Seconds/sample & Relative time \\
\midrule
ReMDM & 14.8 & $1.00\times$ \\
\method{} (no SC) & 16.2 & $1.09\times$ \\
\method{} & 27.3 & $1.84\times$ \\
\bottomrule
\end{tabular}
\end{table}

Table~\ref{tab:owt_matched_mauve} compares generation time at comparable MAUVE.
We timed both methods on the same NVIDIA A100 40 GB in separate runs, including controller overhead for \method{}.
ReMDM quality is from Table~\ref{tab:main_results_v2}.
The speedup is $15.7411 / 6.6149 \approx \mathbf{2.38\times}$.

\begin{table}[ht]
\centering
\caption{OpenWebText generation time at comparable MAUVE.}
\label{tab:owt_matched_mauve}
\begin{tabular}{lrrrr}
\toprule
Method & $T$ & MAUVE $\uparrow$ & PPL $\downarrow$ & Seconds/sample $\downarrow$ \\
\midrule
ReMDM & $1024$ & $0.403$ & $28.6$ & $15.7411$ \\
\method{} & $256$ & $0.40963$ & $19.7193$ & $\mathbf{6.6149}$ \\
\bottomrule
\end{tabular}
\end{table}

\subsubsection{Effect of controller strength}
\label{sec:ablation_lambda}

We first ablate the strength of the repulsive controller by sweeping the
regularization parameter $\lambda$ at $T=128$.
As shown in
Table~\ref{tab:ablation_lambda_sweep}, adding the controller improves PPL
slightly across all tested values of $\lambda$, while MAUVE is more sensitive to
the amount of repulsion.
Moderate repulsion gives the best generation quality:
$\lambda=50$ achieves the highest MAUVE, improving from $0.1264$ without control
to $0.1519$.
Increasing $\lambda$ to $100$ further lowers PPL but reduces MAUVE,
suggesting that overly aggressive suppression of co-updates can remove useful
parallel refinement.
This supports our view of $\lambda$ as a trust-region knob:
it controls how much joint-dependence budget is spent to reduce stale-context
interference.

\begin{table}[ht]
\centering
\caption{Ablation of the controller strength $\lambda$ at $T=128$.
PPL is lower-is-better and MAUVE is higher-is-better.
Best results are in \textbf{bold}; second best are \underline{underlined}.}
\label{tab:ablation_lambda_sweep}
\begin{tabular}{lcc}
\toprule
Setting & PPL $\downarrow$ & MAUVE $\uparrow$ \\
\midrule
No control
& 29.06 & 0.1264 \\
Control $(\lambda=20)$
& 28.49 & 0.1265 \\
Control $(\lambda=30)$
& 28.49 & \underline{0.1363} \\
Control $(\lambda=50)$
& \underline{28.48} & \textbf{0.1519} \\
Control $(\lambda=100)$
& \textbf{28.41} & 0.1335 \\
\bottomrule
\end{tabular}
\end{table}

\subsubsection{Controller on the capped ReMDM-loop baseline}
\label{sec:ablation_remdm_cap_controller}

We next test whether the same controller improves a capped ReMDM-loop baseline.
Here we use $\eta=0.04$ and compare the uncontrolled loop against the controlled
loop with $\lambda=100$.
Table~\ref{tab:ablation_remdm_cap_controller} shows
that the controller improves both PPL and MAUVE at short and medium horizons
($T=128,256,512$).
The improvement is especially pronounced at $T=128$, where
MAUVE increases from $0.018$ to $0.200$, indicating that repulsive control is
most useful when the sampler has a limited refinement budget and stale co-updates
are more damaging.
At $T=1024$, the uncontrolled baseline slightly outperforms
the controlled version, suggesting that very long refinement horizons can
partially correct stale updates on their own, while a strong controller may
become unnecessarily conservative.
The entropy values remain nearly unchanged,
which is consistent with the design of the gate: it reshapes the joint coupling
of updates rather than changing the one-site entropy policy.

\begin{table}[ht]
\centering
\caption{Ablation of the repulsive controller on the capped ReMDM-loop baseline (Algorithm 3 in \citet{wang2025remasking}) with $\eta=0.04$.
PPL is lower-is-better and MAUVE is higher-is-better; entropy is a diversity diagnostic.
The best PPL and MAUVE within each $T$ are in \textbf{bold}.}
\label{tab:ablation_remdm_cap_controller}
\begin{tabular*}{\linewidth}{@{\extracolsep{\fill}}l*{12}{@{}c}@{}}
\toprule
& \multicolumn{4}{c}{PPL $\downarrow$}
& \multicolumn{4}{c}{MAUVE $\uparrow$}
& \multicolumn{4}{c}{Entropy} \\
\cmidrule(lr){2-5} \cmidrule(lr){6-9} \cmidrule(lr){10-13}
Method / $T=$
& 128 & 256 & 512 & 1024
& 128 & 256 & 512 & 1024
& 128 & 256 & 512 & 1024 \\
\midrule
No control
& 67.160 & 49.210 & 37.910 & \textbf{27.700}
& 0.018 & 0.059 & 0.214 & \textbf{0.355}
& 5.57 & 5.52 & 5.45 & 5.32 \\
Control $(\lambda=100)$
& \textbf{66.280} & \textbf{49.080} & \textbf{37.800} & 28.600
& \textbf{0.200} & \textbf{0.075} & \textbf{0.224} & 0.351
& 5.57 & 5.51 & 5.44 & 5.35 \\
\bottomrule
\end{tabular*}
\end{table}

\subsection{Downstream Benchmark on LLaDA}\label{app:llada_results}

\subsubsection{Comparison with additional training-free samplers}
\label{app:training_free_comparison}
Training-free methods also use different rules to revise tokens or accelerate decoding.
SABER~\citep{dong2025saber} combines adaptive decoding with backtracking to revise earlier tokens.
WINO~\citep{hong2025wide} allows earlier predictions to be revoked during parallel decoding.
CoRe~\citep{zhai2026core} uses changes in context to identify tokens to remask.
P2-Self~\citep{peng2025path} uses the denoiser itself to plan which positions to update.
Fast-dLLM~\citep{wu2026fast} combines prefix KV caching with confidence-based parallel unmasking.
KLASS~\citep{kim2026klass} uses confidence and stability across successive predictions to select tokens to unmask.

We evaluate these methods on the same $164$ zero-shot HumanEval prompts using LLaDA-8B-Instruct, a generation limit of $256$ tokens, $32$-token blocks, and the same stopping rules and pass@1 scorer.
We run the P2-Self planner within each block.
Each sampler uses its own update rule and number of denoiser calls.

On GSM8K, we compare these six samplers with \method{} and ReMDM on the same $1{,}319$ test questions, using the five-shot prompts, $256$-token generation limit, $32$-token blocks, and both scoring protocols described in Appendix~\ref{app:llada_details}.
We use the ReMDM result at $k=3$ from Appendix~\ref{app:downstream_paired}.

\begin{table}[ht]
\centering
\caption{HumanEval and GSM8K pass@1 under the shared LLaDA-8B-Instruct evaluation setup.
Scores are percentages.}
\label{tab:training_free_comparison}
\begin{tabular}{lccc}
\toprule
& HumanEval & \multicolumn{2}{c}{GSM8K} \\
\cmidrule(lr){2-2}\cmidrule(lr){3-4}
Sampler & Pass@1 & Flexible & Strict \\
\midrule
SABER & 37.80 & 77.63 & 39.80 \\
WINO & 36.59 & 75.21 & 43.21 \\
CoRe & 24.39 & 74.15 & 43.90 \\
P2-Self & 39.02 & 77.94 & 40.64 \\
Fast-dLLM & 35.98 & 77.79 & 36.69 \\
KLASS & 39.63 & 77.41 & 40.79 \\
ReMDM & 39.63 & 79.45 & 39.88 \\
\method{} & \textbf{46.34} & \textbf{80.44} & \textbf{48.60} \\
\bottomrule
\end{tabular}
\end{table}

\subsubsection{Paired downstream comparisons}
\label{app:downstream_paired}
We compare ReMDM and \method{} at the same correction capacity, with $k=1$ for the $164$ HumanEval problems, $k=3$ for the $1{,}319$ GSM8K test questions, and $k=6$ for TruthfulQA.
On HumanEval, \method{} uses $q=0.70$.
Table~\ref{tab:downstream_paired} gives paired bootstrap intervals across problems for HumanEval and GSM8K and across $20$ paired seeds for TruthfulQA.

\begin{table}[ht]
\centering
\caption{Paired downstream comparisons at matched correction capacity $k$.
The HumanEval and GSM8K scores are percentages, and their differences are percentage points.}
\label{tab:downstream_paired}
\begin{tabular}{lcrrrr}
\toprule
Benchmark and metric & Matched $k$ & ReMDM & \method{} & Difference & Paired 95\% interval \\
\midrule
HumanEval pass@1 & 1 & 39.63 & \textbf{46.34} & $+6.71$ & $[2.44,10.98]$ \\
GSM8K test, flexible & 3 & 79.45 & \textbf{80.44} & $+0.99$ & $[-0.76,2.73]$ \\
GSM8K test, strict & 3 & 39.88 & \textbf{48.60} & $+8.72$ & $[5.53,11.90]$ \\
TruthfulQA $\Delta$ROUGE-1 & 6 & 28.569 & \textbf{29.115} & $+0.546$ & $[0.002,1.083]$ \\
TruthfulQA $\Delta$ROUGE-2 & 6 & 30.151 & \textbf{31.620} & $+1.470$ & $[0.897,2.014]$ \\
TruthfulQA $\Delta$ROUGE-L & 6 & 28.729 & \textbf{29.242} & $+0.512$ & $[-0.040,1.056]$ \\
\bottomrule
\end{tabular}
\end{table}

\subsubsection{Hyperparameter ablations}
Tables~\ref{tab:countdown_ablation}--\ref{tab:math_ablation}
assess local sensitivity around the selected hyperparameters;
Appendix~\ref{app:hyperparameter_protocol} describes the selection protocol.
For Countdown, varying $k=1,\ldots,5$ at $q=0.85$ gives
pass@1 scores of $50.55$--$51.09\%$, consistently above both
baselines in Table~\ref{tab:main_downstream_results}.
Increasing $q$ improves pass@10 but can reduce pass@1.
For HumanEval, all nine displayed configurations exceed both
reported baselines: pass@1 ranges from $42.07$ to $46.34\%$,
versus $39.6\%$ for LLaDA and $39.0\%$ for ReMDM.
For GSM8K, all nine displayed configurations exceed ReMDM
under restricted extraction ($44.96$--$49.36\%$ versus
$40.3\%$), whereas flexible-extraction gains are less consistent.
TruthfulQA is more sensitive, with the best displayed settings
near $q=0.70$--$0.75$ and $k=6$.
These ablations show that several improvements extend beyond
the selected configuration, particularly on HumanEval and
Countdown; they establish local robustness rather than
held-out hyperparameter selection.

\begin{table}[ht]
\centering
\caption{Countdown ablation around the best configuration.
We report pass@1 and pass@10 in percentages.}
\label{tab:countdown_ablation}
\begin{tabular}{cccc}
\toprule
$q$ & $k$ & pass@1 & pass@10 \\
\midrule
0.85 & 1 & 50.94 & 64.06 \\
0.85 & 2 & 50.94 & 63.67 \\
0.85 & 3 & \textbf{51.09} & 64.06 \\
0.85 & 4 & 50.55 & 63.67 \\
0.85 & 5 & 50.66 & 63.28 \\
\midrule
0.75 & 3 & 48.36 & 51.56 \\
0.80 & 3 & 48.20 & 54.30 \\
0.90 & 3 & 47.03 & 75.00 \\
0.95 & 3 & 37.89 & \textbf{79.30} \\
\bottomrule
\end{tabular}
\end{table}

\begin{table}[ht]
\centering
\caption{TruthfulQA single-seed ablation around the best configuration.
We report $\Delta$ROUGE-1/2/L and their average.}
\label{tab:truthfulqa_ablation}
\begin{tabular}{cccccc}
\toprule
$q$ & $k$ & $\Delta$ROUGE-1 & $\Delta$ROUGE-2 & $\Delta$ROUGE-L & Avg. \\
\midrule
0.75 & 3 & 26.25 & 29.45 & 26.40 & 27.36 \\
0.75 & 4 & 26.19 & 29.49 & 26.31 & 27.33 \\
0.75 & 5 & 27.74 & 30.93 & 27.94 & 28.87 \\
0.75 & 6 & \textbf{28.45} & \textbf{31.06} & \textbf{28.72} & \textbf{29.41} \\
0.75 & 7 & 25.54 & 27.07 & 25.93 & 26.18 \\
\midrule
0.65 & 6 & 27.29 & 29.58 & 27.37 & 28.08 \\
0.70 & 6 & \textbf{28.45} & 30.85 & 28.42 & 29.24 \\
0.80 & 6 & 25.70 & 27.94 & 25.83 & 26.49 \\
0.85 & 6 & 26.32 & 28.13 & 26.57 & 27.01 \\
0.90 & 6 & 22.75 & 24.14 & 22.95 & 23.28 \\
\bottomrule
\end{tabular}
\end{table}

\begin{table}[ht]
\centering
\caption{HumanEval single-seed ablation around the best configuration.
We report pass@1 in percentages.}
\label{tab:humaneval_ablation}
\begin{tabular}{ccc}
\toprule
$q$ & $k$ & pass@1 \\
\midrule
0.70 & 1 & \textbf{46.34} \\
0.70 & 2 & 45.12 \\
0.70 & 3 & 45.12 \\
0.70 & 4 & 45.73 \\
0.70 & 5 & 45.73 \\
\midrule
0.65 & 1 & 43.90 \\
0.75 & 1 & 42.68 \\
0.80 & 1 & 43.29 \\
0.85 & 1 & 42.07 \\
\bottomrule
\end{tabular}
\end{table}

\begin{table}[ht]
\centering
\caption{GSM8K ablation around the best configuration.
We report flexible and restricted pass@1 in percentages.}
\label{tab:gsm8k_ablation}
\begin{tabular}{cccc}
\toprule
$q$ & $k$ & flexible pass@1 & restricted pass@1 \\
\midrule
0.65 & 1 & 78.39 & 48.90 \\
0.65 & 2 & 78.24 & 47.31 \\
0.65 & 3 & \textbf{80.44} & 48.60 \\
0.65 & 4 & 78.47 & \textbf{49.36} \\
0.65 & 5 & 78.62 & 45.34 \\
\midrule
0.60 & 3 & 79.38 & {49.20} \\
0.70 & 3 & 79.53 & 46.10 \\
0.75 & 3 & 78.47 & 45.34 \\
0.80 & 3 & 78.01 & 44.96 \\
\bottomrule
\end{tabular}
\end{table}

\begin{table}[ht]
\centering
\caption{MATH ablation around the best configuration.
We report accuracy in percentages.}
\label{tab:math_ablation}
\begin{tabular}{ccc}
\toprule
$q$ & $k$ & Accuracy (\%) \\
\midrule
0.85 & 4 & 33.82 \\
0.85 & 5 & 34.08 \\
0.85 & 6 & \textbf{34.10} \\
0.85 & 7 & 34.04 \\
\midrule
0.75 & 6 & 33.32 \\
0.80 & 6 & 33.32 \\
0.90 & 6 & 34.08 \\
0.95 & 6 & 33.62 \\
\bottomrule
\end{tabular}
\end{table}

\FloatBarrier
\section{Generated Samples}
\label{app:samples}

\begingroup
\raggedright
We show several representative cases where \method{} gives the correct answer while both vanilla LLaDA and ReMDM make the same or similar error.

\paragraph{GSM8K: quantity tracking.}
\textbf{Question.}
John buys twice as many red ties as blue ties.
The red ties cost 50\% more than blue ties.
He spent \$200 on blue ties that cost \$40 each.
How much did he spend on ties?

\textbf{Gold answer.} 800.

\textbf{LLaDA.} \badans{1400}.
The model treats John as buying 10 blue ties, although \$200 at \$40 each gives only 5 blue ties.

\textbf{LLaDA+ReMDM.} \badans{1400}.
The same counting error is made before computing the red-tie cost.

\textbf{LLaDA+\method{}.} \goodans{800}.
The model computes 5 blue ties, 10 red ties, \$600 spent on red ties, and \$800 total.

\medskip

\paragraph{GSM8K: interpreting round trips.}
\textbf{Question.}
Blake and Kelly are having a contest to see who can run the most in 15 minutes.
They decide to do it on a football field that is 100 yards long.
Blake runs back and forth 15 times.
Kelly runs back and forth once, and then runs to the 40-yard line and back 34 times.
How much farther does the winner run than the loser?

\textbf{Gold answer.} 80.

\textbf{LLaDA.} \badans{1320}.
The model counts Blake's ``back and forth'' distance as $15\times100$ rather than $15\times200$.

\textbf{LLaDA+ReMDM.} \badans{1320}.
The same round-trip error leads to the wrong winner margin.

\textbf{LLaDA+\method{}.} \goodans{80}.
The model correctly computes Blake's distance as 3000 yards and Kelly's as 2920 yards.

\medskip

\paragraph{HumanEval: base conversion.}
\textbf{Task.} \texttt{HumanEval/44}, \texttt{change\_base(x, base)}.
Convert an integer to a string representation in a base below 10.

\textbf{LLaDA.} \badans{\texttt{result.append(str(remainder)); return ''.join(result)}}.
The digits are appended in least-significant-first order, so the output is reversed.

\textbf{LLaDA+ReMDM.} \badans{\texttt{result.append(str(remainder)); return ''.join(result)}}.
ReMDM makes the same ordering mistake.

\textbf{LLaDA+\method{}.} \goodans{\texttt{result = str(remainder) + result}}.
The generated solution prepends each new digit and passes the tests.

\medskip

\paragraph{HumanEval: sorting by a compound key.}
\textbf{Task.} \texttt{HumanEval/116}, \texttt{sort\_array(arr)}.
Sort non-negative integers by the number of ones in their binary representation, breaking ties by the integer value.

\textbf{LLaDA.} \badans{\texttt{return sorted(arr, key=lambda x: (x, bin(x).count('1')))}}.
The model sorts primarily by the integer value.

\textbf{LLaDA+ReMDM.} \badans{\texttt{return sorted(arr, key=lambda x: (x, bin(x).count('1')))}}.
The same incorrect key order is used.

\textbf{LLaDA+\method{}.} \goodans{\texttt{return sorted(arr, key=lambda x: (bin(x).count('1'), x))}}.
The generated solution uses the specified primary and secondary keys.
\par\endgroup

\end{document}